\pdfoutput=1
\RequirePackage{fix-cm}
\documentclass[10pt,twocolumn,letterpaper]{article}
\usepackage[pagenumbers]{cvpr}
\usepackage{algorithm}
\usepackage{stfloats}
\usepackage{algpseudocode}
\usepackage{booktabs}
\usepackage{colortbl}
\definecolor{imagefamily}{HTML}{E6F5FF}
\definecolor{queryfamily}{HTML}{E6FAEE}
\definecolor{setfamily}{HTML}{FFFBE8}
\definecolor{oursrow}{HTML}{FFE8D6}
\definecolor{fullrow}{HTML}{F7F7F7}
\DeclareRobustCommand{\tablekey}[2]{{\setlength{\fboxsep}{1pt}\colorbox{#1}{#2}}}
\usepackage{pifont}
\usepackage{tikz}
\usetikzlibrary{arrows.meta,positioning,fit,backgrounds}

\newcommand{\R}{\mathbb{R}}
\newcommand{\KL}{D_{\mathrm{KL}}}
\newcommand{\JSD}{\mathcal{J}}

\usepackage{microtype}
\usepackage{tabularx}
\definecolor{linkblue}{rgb}{0.12,0.35,0.57}
\usepackage[breaklinks,colorlinks,allcolors=linkblue,bookmarksnumbered,unicode]{hyperref}
\hypersetup{
  pdftitle={Keep the Whole in Mind: Metacognition-guided Visual Evidence Selection for Edge\textendash Cloud Inference},
  pdfauthor={Wenhao Li, Jiamei Li, Ruozhao Yang, Jiangming Shi, Anran Li, Ming Hu},
  pdflang={en}
}
\title{Keep the Whole in Mind: Metacognition-guided\\
Visual Evidence Selection for Edge--Cloud Inference}
\author{%
  Wenhao Li$^{1}$\quad Jiamei Li$^{1}$\quad Ruozhao Yang$^{2}$\quad
  Jiangming Shi$^{1\dagger}$\quad Anran Li$^{3\dagger}$\quad Ming Hu$^{1\dagger}$\\[5pt]
  {\normalsize $^{1}$East China Normal University\qquad $^{2}$Singapore Management University}\\[2pt]
  {\normalsize $^{3}$University of Science and Technology of China}\\[3pt]
  {\small $^\dagger$\,Project supervisors}%
}
\makeatletter
\renewcommand{\@maketitle}{%
  \begingroup\centering
    {\fontsize{16}{19}\selectfont\bfseries\@title\par}
    \vspace{12pt}
    {\large\begin{tabular}{@{}c@{}}\@author\end{tabular}\par}
    \vspace{17pt}
  \endgroup}
\makeatother
\AddToHook{para/begin}[mainfit]{\looseness=-1}
\AtBeginDocument{%
  \setlength{\abovedisplayskip}{3pt plus 1pt minus 1pt}%
  \setlength{\belowdisplayskip}{3pt plus 1pt minus 1pt}%
  \setlength{\abovedisplayshortskip}{3pt plus 1pt}%
  \setlength{\belowdisplayshortskip}{3pt plus 1pt}%
}
\makeatletter
\renewcommand\paragraph{\@startsection{paragraph}{4}{\z@}{3pt plus 1pt minus 1pt}{-1em}{\normalfont\normalsize\bfseries}}
\def\cvprsection{\@startsection{section}{1}{\z@}{-6pt plus -1pt minus -1pt}{3pt}{\large\bf}}
\def\cvprsubsection{\@startsection{subsection}{2}{\z@}{-5pt plus -1pt minus -1pt}{2pt}{\elvbf}}
\makeatother

\begin{document}
\maketitle
\begin{abstract}
Edge--cloud collaborative inference supports resource-constrained devices by selecting informative visual features locally and transmitting them to a powerful cloud model for reasoning.
Removing unnecessary features reduces communication overhead and cloud-side computation.
However, feature selection can concentrate on a few highly attended objects or regions, retaining redundant details while overlooking complementary evidence required to answer the question.
We propose a metacognition-guided visual evidence selection framework.
Here, metacognition refers to monitoring and regulating the model's question-driven visual focus using an image-description reference that provides a global view of the image.
Specifically, a compact edge model extracts attention under a general image-description prompt as a global visual reference and compares it with question-conditioned attention to determine priorities across attention heads and layers.
Guided by these priorities, a hierarchical coverage mechanism tracks the evidence retained for each attention response and progressively selects features that supplement undercovered responses.
The transmission budget controls both the number of retained features and the diminishing returns of additional coverage.
Our framework requires no additional training and uploads selected original features for cloud inference.
Experiments on 15 benchmark subsets with InternVL and Qwen demonstrate improved answer quality over representative pruning baselines, including IF-Prune.
At 12.5\% retention, our method improves the average dataset score over the strongest evaluated baseline by 2.38 and 13.34 percentage points on InternVL and Qwen, respectively.
End-to-end measurements further show latency reductions over full-feature upload under constrained communication bandwidth.
\end{abstract}

\section{Introduction}
\label{sec:introduction}
\begin{figure}[t]
\centering
\includegraphics[width=\linewidth]{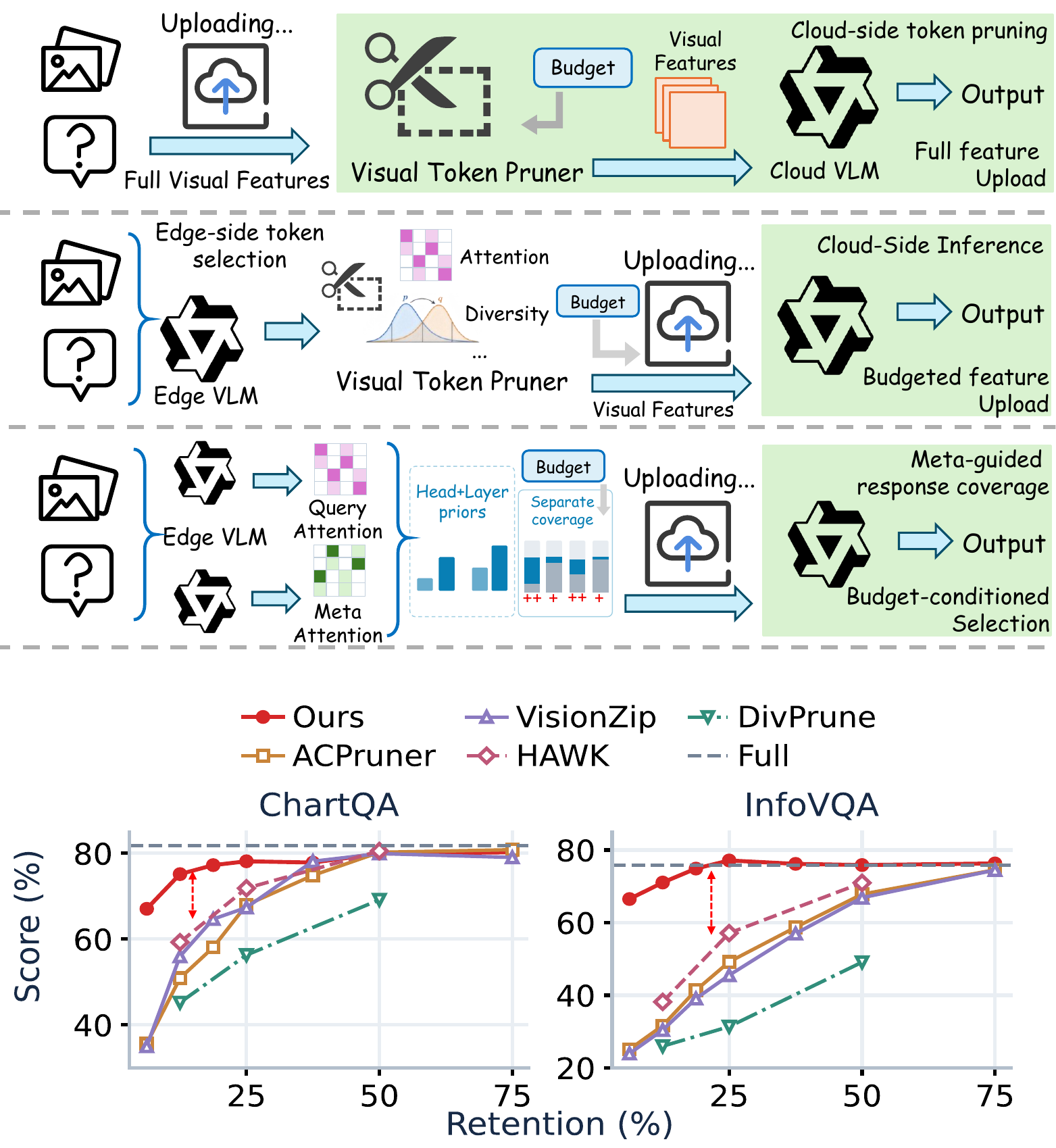}
\caption{Budget-conditioned edge--cloud inference (top) and retention-quality comparison on ChartQA and InfoVQA (bottom).}
\label{fig:dense_budget}
\end{figure}

Vision-language models (VLMs) have demonstrated strong capabilities across diverse visual understanding tasks, including document analysis, chart reasoning, and visual question answering~\citep{chen2024far,opengvlab2024internvl2}.
Deploying these models on resource-constrained devices has driven the development of edge-cloud collaborative reasoning, where visual processing is performed locally and larger cloud-based models generate answers~\citep{li2025distributed}.
However, high-resolution images generate a large number of visual tokens that result in significant transmission overhead.

Existing visual token reduction methods have explored visual saliency, question-conditioned relevance, and subset-level complementarity.
Image-driven methods retain salient visual content or reduce feature redundancy~\citep{yang2025visionzip,zhang2025vispruner,alvar2025divprune}.
Question-conditioned methods leverage text--visual interactions to identify task-relevant evidence~\citep{zhang2025sparsevlm,zhu2026hawk}, while IF-Prune enables pre-upload selection using a compact VLM~\citep{sun2026ifprune}.
Set-aware methods further consider the relationships among selected tokens, using diversity or coverage objectives to preserve complementary evidence~\citep{wen2025dart,li2026acpruner,yang2026last}.
However, selecting relevant and complementary visual tokens does not necessarily ensure adequate coverage of the visual evidence needed to answer a given question.

Despite these advances, the three families leave distinct challenges under a strict upload budget.
\newline\ding{182}\ \textbf{Question-specific priorities.}
Image-driven preservation retains salient or diverse content, but visual prominence alone does not identify the evidence required by a particular question.
\newline\ding{183}\ \textbf{Uncovered responses.}
Question-conditioned scoring identifies relevant tokens, but pooling head and layer responses into token scores obscures which responses the selected set has already covered and which still lack evidence.
\newline\ding{184}\ \textbf{Budget-dependent allocation.}
Set-aware selection accounts for complementarity, yet coverage of image tokens or feature representatives does not directly specify how a supplied budget should alter the allocation of evidence across decoder responses.
Together, these challenges lead to a central question: \textbf{\emph{How can a compact edge model allocate a limited upload budget across question-dependent visual responses before the cloud model answers?}}

\begin{figure*}[!b]
\centering
\includegraphics[width=\textwidth]{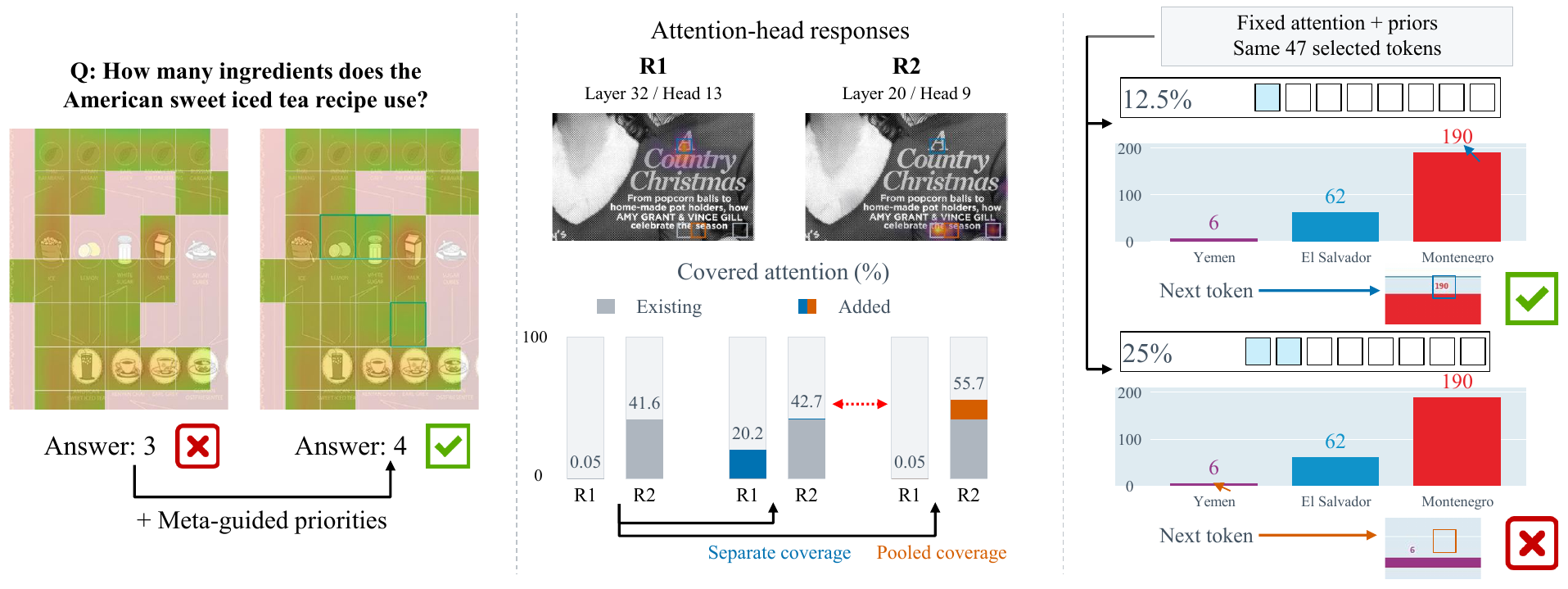}

\begin{subfigure}[b]{0.32\textwidth}
\centering
\caption{}\label{fig:prestudy_monitoring}
\end{subfigure}\hfill
\begin{subfigure}[b]{0.32\textwidth}
\centering
\caption{}\label{fig:prestudy_separate}
\end{subfigure}\hfill
\begin{subfigure}[b]{0.32\textwidth}
\centering
\caption{}\label{fig:prestudy_budget}
\end{subfigure}
\caption{Three observations motivating visual evidence selection. (a) InfoVQA 95198: no-reference (left) and Complete (right), InternVL2-8B retaining 160/1,280 tokens. Shared question attention is shown on a logarithmic scale; white masks indicate omitted tokens and green outlines mark additions. Predictions are 3 and 4 (correct). (b) OCRBench 516: responses R1 (L32/H13) and R2 (L20/H9) share a two-token prefix (gray). Separate coverage selects blue, while pooled coverage selects orange. Bars show existing (gray) and added (colored) attention coverage, initially 0.053\% and 41.612\%. (c) ChartQA 520: with attention, priors, and a 47-token prefix fixed, changing the budget scale from 12.5\% to 25\% switches the next selection from blue (190) to orange (beside 6). Insets retain original pixels and token boundaries; eight-cell bars indicate retention ratios.}
\label{fig:prestudy_observations}
\end{figure*}

The three observations in \Cref{sec:prestudy} motivate separating response priority, accumulated coverage, and budget-dependent allocation.
First, meta-guided prioritization changes which evidence is retained under the same question and token budget: in a tea-recipe example, Complete retains additional ingredient and connecting-line regions (\Cref{fig:prestudy_monitoring}).
This motivates comparing question and image-description responses to assign priorities to heads and layers, a form of meta-cognitive monitoring.
Second, after an identical selection prefix, different responses can have very different covered masses, and candidate tokens can supplement different responses (\Cref{fig:prestudy_separate}).
The selector should therefore remember coverage separately, so a token's value reflects what it adds to the responses that remain undercovered.
Third, even with attention, priorities, and the selected set held fixed, changing the budget scale can reverse the next-token preference (\Cref{fig:prestudy_budget}).
This motivates allowing the budget to regulate diminishing returns during selection, in addition to setting the final token count.

Motivated by these insights, we develop a budget-conditioned visual evidence selection framework for edge-cloud question answering (\Cref{fig:method}).
Specifically, a compact edge VLM compares attention under the input question and a general image-description reference to establish priorities for individual attention heads and layers.
We then maintain separate coverage states for these responses and greedily select tokens based on their marginal gains under a hierarchical coverage objective, progressively reducing the benefit of redundant evidence.
Furthermore, the retention budget controls both the number of selected tokens and the saturation of the coverage objective, adapting evidence selection to different communication constraints.
Finally, the selected original visual features are transmitted to the cloud VLM for answer generation.

Our contributions are as follows.
\begin{itemize}
\setlength{\itemsep}{0pt}
\setlength{\parsep}{0pt}
  \item \textbf{Improved edge-cloud architecture.} We improve edge-cloud visual question answering by integrating budget-conditioned evidence selection into the compact edge VLM, which selects original visual features for upload to the cloud decoder (\Cref{sec:method}).
  \item \textbf{Response monitoring and allocation.} We introduce a meta-attention-based response-monitoring mechanism to determine head and layer priorities, together with a hierarchical selection strategy that tracks their coverage separately and adjusts diminishing returns to the upload budget (\Cref{sec:coverage}).
  \item \textbf{Experimental validation.} Experiments on 15 benchmark subsets with InternVL and Qwen evaluate answer quality, component effects, and end-to-end latency. Our 3B/7B framework achieves Avg$_{15}$ scores of 65.77 and 74.61 while retaining only 12.5\% and 25\% of visual tokens, respectively (\Cref{sec:experiments}).
\end{itemize}

\section{Related Work}
\label{sec:related}

Edge-cloud VLM inference distributes visual processing and answer generation across devices, making the transmitted visual representation a key factor in communication efficiency~\citep{li2025distributed}.
Visual token reduction further seeks to preserve informative visual content while limiting the amount of transmitted information~\citep{yuan2026tofc,hsu2026progressive}.
Existing approaches primarily exploit image-derived importance, question-conditioned relevance, and subset-level interactions to guide token selection (\Cref{tab:pruning_designs}).
\begin{table}[!htbp]
\centering
\fontsize{8}{9.5}\selectfont
\setlength{\tabcolsep}{1pt}
\begin{tabular*}{\linewidth}{@{\extracolsep{\fill}}lllcc@{}}
\toprule
Method & Guidance & Subset rule & Train & Proxy \\
\midrule
VisionZip~\citep{yang2025visionzip} & Vision attn. & Saliency + merge & \ding{55} & \ding{55} \\
VisPruner~\citep{zhang2025vispruner} & Vision attn. & Saliency + diversity & \ding{55} & \ding{55} \\
DivPrune~\citep{alvar2025divprune} & Features & Max--min diversity & \ding{55} & \ding{55} \\
\midrule
FastV~\citep{chen2024fastv} & LM attn. & Attention ranking & \ding{55} & \ding{55} \\
HAWK~\citep{zhu2026hawk} & Head weights & Attention ranking & \ding{55} & \ding{55} \\
IF-Prune~\citep{sun2026ifprune} & Info. flow & Importance ranking & \ding{51} & \ding{51} \\
LAST~\citep{yang2026last} & Query attn. & Weighted $k$-center & \ding{55} & \ding{51} \\
\midrule
DART~\citep{wen2025dart} & V/T pivots & Deduplication & \ding{55} & \ding{55} \\
ACPruner~\citep{li2026acpruner} & Attn. + nouns & Token coverage & \ding{55} & \ding{55} \\
\midrule
\textbf{Ours} & Query/meta attn. & \textbf{Head--layer coverage} & \ding{55} & \ding{51} \\
\bottomrule
\end{tabular*}
\caption{\textbf{Comparison of pruning methods.} Train: selector training. Proxy: separate compact guidance VLM. HAWK uses offline head calibration. V/T: visual/text. Meta: attention from the image-description prompt.}
\label{tab:pruning_designs}
\end{table}

\noindent\textbf{Image-driven visual compression.}
Image-driven methods reduce visual tokens by exploiting visual saliency and feature redundancy.
VisionZip retains dominant tokens using visual attention and merges the remaining tokens into contextual representatives~\citep{yang2025visionzip}.
VisPruner combines attention-based important-token selection with similarity-based pruning to retain a diverse complement~\citep{zhang2025vispruner}.
DivPrune formulates subset selection as a max--min diversity problem in visual feature space~\citep{alvar2025divprune}.
Although effective at preserving salient or diverse visual information, these methods do not explicitly account for the information required by a specific question.

\noindent\textbf{Question-conditioned guidance.}
Question-conditioned methods exploit text--visual interactions to identify evidence relevant to the input question.
FastV uses early-layer attention to guide subsequent token pruning~\citep{chen2024fastv}, while SparseVLM leverages visual-relevant text tokens to estimate token importance~\citep{zhang2025sparsevlm}.
HAWK~\citep{zhu2026hawk} and HAP~\citep{sun2026hap} further account for differences among attention heads through importance weighting and prompt-guided alignment.
E2S-Pruner models head-level evidence reliability and cross-layer conflicts~\citep{qian2026e2spruner}.
To obtain guidance without relying on the target model's full decoding process, IF-Prune employs a compact VLM with a variational information bottleneck~\citep{sun2026ifprune}, while LAST uses last-query-token attention to guide diversity-aware selection at the edge~\citep{yang2026last}.
Our method derives meta-guided priorities for individual head--layer responses and preserves their structure during subsequent coverage optimization.

\noindent\textbf{Set-aware evidence selection.}
Set-aware methods consider interactions among selected tokens to reduce redundancy and preserve complementary information.
Duplication reduction and relevance-anchored expansion favor complementary tokens~\citep{wen2025dart,oh2026anchorprune}, while balanced covering combines prompt alignment with visual preservation~\citep{li2025mob}.
Coverage objectives differ in what the selected evidence represents: attention relationships~\citep{li2026acpruner}, projected feature evidence~\citep{zhu2026coverpruner}, or visual targets weighted by query-conditioned utility~\citep{he2026qcpruner}.
These formulations make subset interactions explicit beyond individual relevance scores and can incorporate question guidance.
Capacity adaptation is a further design choice: a sample-specific token floor can be derived from question-conditioned uncertainty and text density~\citep{ding2026etprune}.
Our covered units are the native question-conditioned head and layer responses, with coverage measured by their retained attention probability mass.
Fixed question/meta-guided priors weight these units within a nested concave objective.
The supplied retention ratio sets both the subset size and the coverage saturation scale, while each selected token changes the marginal gain of the remaining candidates.

\section{Preliminary Study}
\label{sec:prestudy}

\begin{figure*}[!t]
  \centering
  \includegraphics[width=\textwidth]{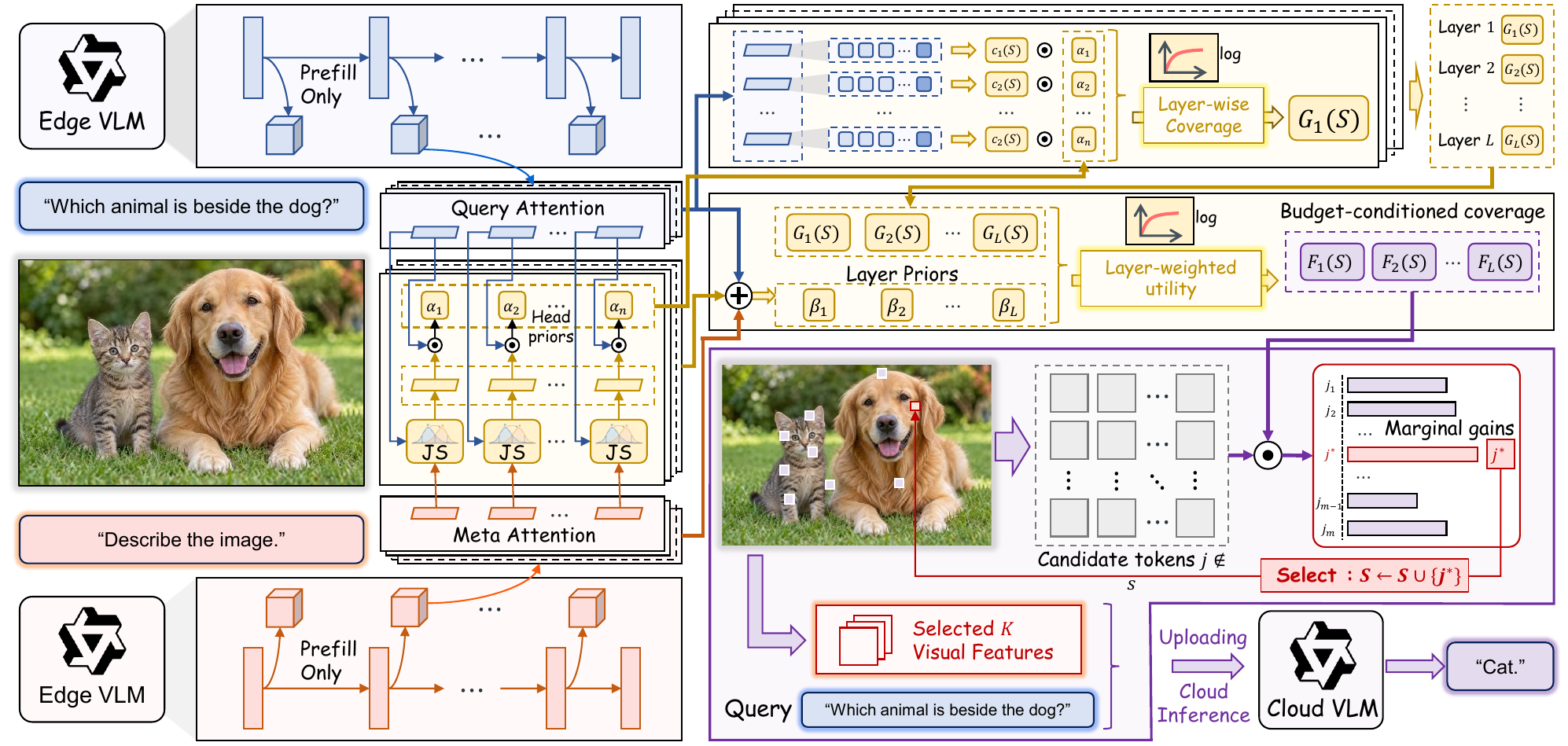}
  \caption{Workflow of meta-guided visual evidence selection. Question and meta prefills provide head and layer priors. Layer-wise coverage and budget-conditioned marginal gains guide greedy selection, updating the shared token set $S$ after each addition. The selected $K$ original visual features and the question are sent to the cloud model for answer generation.}
  \label{fig:method}
\end{figure*}

We examine three attention and token-selection comparisons: an InternVL2-8B recipe example and two Qwen edge--cloud selection comparisons. They motivate meta-guided priorities, separate coverage tracking, and budget-dependent allocation.

\noindent\textbf{\ding{182}~Meta-guided prioritization changes which evidence is retained.}
InfoVQA 95198 asks how many ingredients American sweet iced tea uses. With the same native InternVL2-8B model, question, and 160-token budget, Complete adds lemon, white-sugar, and connecting-line regions relative to no-reference (\Cref{fig:prestudy_monitoring}). Historical answers are 3 without reference and the correct 4 with Complete. Both panels use identical question attention: they compare retained evidence. This selected case motivates meta-guided priorities without isolating any single region's causal contribution.
\textbf{\ding{183}~Separate coverage reveals which responses need additional evidence.}
Once selection begins, the relevant distinction is whether a candidate supplements a little-covered response or reinforces an already covered one. In OCRBench 516, Separate coverage and pooled coverage share the first two selected tokens but then choose different regions: Separate coverage selects the title, while pooled coverage selects nearby explanatory text (\Cref{fig:prestudy_separate}). The two responses have covered masses of 0.00053 and 0.41612. The candidates add more coverage to different responses. Tracking coverage separately therefore lets the selector distinguish between strengthening an already covered response and supplementing one that still lacks evidence.
\textbf{\ding{184}~The next-token preference can change with the available budget.}
Beyond tracking coverage, the selector must decide how to allocate its remaining capacity. For ChartQA 520, we fix the attention, priors, and first 47 selected tokens and vary only the budget scale (\Cref{fig:prestudy_budget}). At scale 0.125, the candidate with the highest marginal gain contains the value 190. At 0.25, another candidate beside the value 6 ranks first. Changing the budget scale therefore changes the next choice even before the token limit is reached. This observation motivates using the budget to regulate marginal gains throughout selection, so that the available capacity influences which evidence to add next.

These observations lead to three design choices: use meta-guided response priorities, keep a separate coverage state for each response, and let the budget affect subsequent token choices. The ablation study evaluates the contribution of each component.

\section{Methodology}
\label{sec:method}
\begin{table*}[t]
  \centering
  \caption{Quality comparison of visual token pruning methods on InternVL2-8B across 15 benchmarks. Bold indicates the best compressed results. Grounding is uncached, and FastV/DART retain full early context. Colors: \tablekey{imagefamily}{image-driven}, \tablekey{queryfamily}{question-conditioned}, \tablekey{setfamily}{set-aware}, and \tablekey{oursrow}{ours}. $\dagger$: InternVL adaptation (IF-Prune uses a separate trained 1B selector); $\ddagger$: paper implementation.}
  \label{tab:native_main}
  \begingroup
  \fontsize{8}{8.8}\selectfont
  \setlength{\tabcolsep}{1.7pt}
\setlength{\aboverulesep}{0.25ex}
\setlength{\belowrulesep}{0.4ex}
  \renewcommand{\arraystretch}{1.02}
  \resizebox{\textwidth}{!}{\begin{tabular}{@{}llrrrrrrrrrrrrrrrr@{}}
    \toprule
\multicolumn{2}{l}{} & \multicolumn{4}{c}{Documents / OCR} & \multicolumn{3}{c}{General understanding} & \multicolumn{5}{c}{Reasoning / knowledge} & \multicolumn{3}{c}{Grounding} & \\
\cmidrule(lr){3-6}\cmidrule(lr){7-9}\cmidrule(lr){10-14}\cmidrule(lr){15-17}
Method & Venue & Doc & Chart & OCR & Info & GQA & POPE & MME & MMStar & AI2D & MMB-CN & SQA & SEED & RC & RC+ & RCg & Avg$_{15}$ \\
    \midrule
\rowcolor{fullrow} Full (100\%) & -- & 73.78 & 82.63 & 79.00 & 61.38 & 64.58 & 71.74 & 81.25 & 56.67 & 85.94 & 82.81 & 93.75 & 76.47 & 86.32 & 80.00 & 77.60 & 76.93 \\
    \midrule
    \multicolumn{18}{@{}l}{\textit{12.5\% visual-token retention}} \\
\rowcolor{imagefamily} VisionZip & CVPR25 & 24.02 & 26.35 & 14.00 & 27.41 & 56.25 & 65.85 & 61.61 & 43.00 & 72.40 & 67.19 & 89.58 & 61.61 & 22.89 & 18.12 & 20.77 & 44.74 \\
\rowcolor{imagefamily} VisPruner & ICCV25 & 24.97 & 31.44 & 6.00 & 25.79 & 52.08 & 43.48 & 55.36 & 41.33 & 72.92 & 60.94 & 83.33 & 60.37 & 16.58 & 22.19 & 21.86 & 41.24 \\
\rowcolor{imagefamily} DivPrune & CVPR25 & 36.94 & 47.31 & 28.00 & 27.32 & 54.17 & 34.78 & 67.86 & 44.33 & 76.39 & 71.09 & 89.58 & 62.23 & 21.58 & 24.69 & 18.03 & 46.95 \\
\rowcolor{queryfamily} FastV & ECCV24 & 22.84 & 38.32 & 24.50 & 28.04 & 43.75 & 43.48 & 62.50 & 44.33 & 73.96 & 66.41 & 91.67 & 56.97 & 22.11 & 20.00 & 17.49 & 43.76 \\
\rowcolor{queryfamily} HAWK & CVPR26 & 16.07 & 32.04 & 18.00 & 22.94 & 54.17 & 50.00 & 63.39 & 41.33 & 71.18 & 67.97 & 91.67 & 62.23 & 18.16 & 17.81 & 11.48 & 42.56 \\
\rowcolor{queryfamily} IF-Prune$^\dagger$ & CVPR26 & 71.10 & 68.26 & \textbf{64.50} & 52.31 & 56.25 & \textbf{75.79} & \textbf{81.25} & 48.67 & 81.42 & 76.56 & 89.58 & \textbf{75.54} & 63.68 & 64.06 & 56.28 & 68.35 \\
\rowcolor{setfamily} DART & EMNLP25 & 20.42 & 43.71 & 32.00 & 25.69 & 47.92 & 58.54 & 57.14 & 43.00 & 75.52 & 67.19 & 77.08 & 59.13 & 20.00 & 23.44 & 19.13 & 44.66 \\
\rowcolor{setfamily} CDPruner$^\ddagger$ & NeurIPS25 & 20.83 & 20.36 & 14.50 & 22.96 & 58.33 & 46.75 & 54.46 & 41.33 & 74.65 & 65.62 & 81.25 & 63.16 & 13.68 & 11.56 & 10.93 & 40.03 \\
\rowcolor{setfamily} SCOPE$^\dagger$ & NeurIPS25 & 17.90 & 41.02 & 23.00 & 29.34 & 58.33 & 56.00 & 68.75 & 45.00 & 74.13 & 70.31 & 87.50 & 65.02 & 30.79 & 35.31 & 28.96 & 48.76 \\
\rowcolor{setfamily} ACPruner & 2026 & 28.19 & 49.70 & 30.00 & 28.77 & 54.17 & 69.77 & 78.57 & 44.33 & 78.99 & 71.88 & \textbf{93.75} & 65.94 & 37.11 & 38.44 & 32.79 & 53.49 \\
\rowcolor{oursrow} Ours & -- & \textbf{73.69} & \textbf{76.35} & 46.00 & \textbf{56.69} & \textbf{66.67} & \textbf{75.79} & 73.21 & \textbf{51.33} & \textbf{82.47} & \textbf{78.12} & \textbf{93.75} & 75.23 & \textbf{76.05} & \textbf{74.38} & \textbf{61.20} & \textbf{70.73} \\
\midrule
    \multicolumn{18}{@{}l}{\textit{25\% visual-token retention}} \\
\rowcolor{imagefamily} VisionZip & CVPR25 & 36.98 & 59.58 & 34.00 & 35.88 & 60.42 & 65.06 & 66.96 & 47.33 & 78.47 & 75.00 & 87.50 & 65.94 & 48.16 & 49.69 & 39.34 & 56.69 \\
\rowcolor{imagefamily} VisPruner & ICCV25 & 39.97 & 54.49 & 25.00 & 33.57 & 62.50 & 64.29 & 64.29 & 49.00 & 75.87 & 75.78 & 89.58 & 71.21 & 51.05 & 54.69 & 45.36 & 57.11 \\
\rowcolor{imagefamily} DivPrune & CVPR25 & 40.01 & 64.67 & 44.00 & 36.48 & 60.42 & 62.79 & 75.00 & 51.33 & 81.42 & 75.78 & 91.67 & 71.52 & 51.84 & 52.19 & 42.08 & 60.08 \\
\rowcolor{queryfamily} FastV & ECCV24 & 45.92 & 64.07 & 48.50 & 35.37 & 54.17 & 71.43 & 69.64 & 48.33 & 80.90 & 76.56 & 91.67 & 68.11 & 53.95 & 45.31 & 44.26 & 59.88 \\
\rowcolor{queryfamily} HAWK & CVPR26 & 39.00 & 57.78 & 41.50 & 29.51 & 58.33 & 68.97 & 66.96 & 48.00 & 77.95 & 76.56 & 89.58 & 68.42 & 47.63 & 44.38 & 39.89 & 56.96 \\
\rowcolor{queryfamily} IF-Prune$^\dagger$ & CVPR26 & 75.00 & 75.15 & \textbf{74.50} & 55.74 & 56.25 & 67.42 & \textbf{81.25} & 51.33 & 83.16 & 75.00 & 87.50 & 77.09 & 77.11 & 74.38 & 67.21 & 71.87 \\
\rowcolor{setfamily} DART & EMNLP25 & 45.40 & 63.17 & 51.50 & 36.92 & 52.08 & 71.43 & 70.54 & 47.33 & 77.95 & 74.22 & 85.42 & 66.25 & 48.68 & 46.56 & 42.08 & 58.64 \\
\rowcolor{setfamily} CDPruner$^\ddagger$ & NeurIPS25 & 28.83 & 31.14 & 23.50 & 27.28 & 56.25 & 52.50 & 62.50 & 44.33 & 77.95 & 75.00 & 89.58 & 69.97 & 28.16 & 30.94 & 30.60 & 48.57 \\
\rowcolor{setfamily} SCOPE$^\dagger$ & NeurIPS25 & 48.93 & 62.87 & 45.00 & 36.51 & 60.42 & 67.42 & 77.68 & 49.00 & 80.38 & 77.34 & 87.50 & 69.66 & 64.21 & 62.19 & 54.64 & 62.92 \\
\rowcolor{setfamily} ACPruner & 2026 & 47.02 & 75.45 & 54.50 & 39.78 & 56.25 & \textbf{71.74} & 78.57 & 51.67 & 82.99 & 78.12 & 89.58 & 72.76 & 68.42 & 67.81 & 51.91 & 65.77 \\
\rowcolor{oursrow} Ours & -- & \textbf{75.27} & \textbf{79.34} & 57.00 & \textbf{59.76} & \textbf{68.75} & \textbf{71.74} & 78.57 & \textbf{54.00} & \textbf{85.42} & \textbf{81.25} & \textbf{93.75} & \textbf{77.40} & \textbf{82.11} & \textbf{80.62} & \textbf{71.58} & \textbf{74.44} \\
\bottomrule
  \end{tabular}}
  \endgroup
\end{table*}

We formalize budgeted feature selection before describing the framework in \Cref{fig:method}.

\subsection{Preliminaries}
\label{sec:interface}
Given an image input $x$ and a question $q$, a frozen visual encoder produces $Z=E(x)\in\R^{N\times d}$.
Candidates follow native tile and spatial indices across all input images.
The edge and cloud have separate frozen connectors and decoders.
For retention ratio $r\in(0,1]$, an edge selector $A_e$ chooses indices $S\subseteq\{0,\ldots,N-1\}$ with
\begin{equation}
  S=A_e(Z,q,r),\qquad |S|=K=\lceil rN\rceil.
  \label{eq:budget}
\end{equation}
The edge uploads original features $Z_S$, their indices, and $q$.
The cloud answers as $\hat y_S=C(q,\Pi_c(Z_S))$ using connector $\Pi_c$ and decoder $C$, with fixed source ordering, positional policy, and decoding rule.

Our goal is to maximize cloud answer quality under this upload constraint.
For a task distribution $\mathcal D$ with reference answers $y^\star$ and scoring function $\mathcal U$, define
\begin{equation}
  \mathcal Q_r(A_e)=
  \mathbb E_{(x,q,y^\star)\sim\mathcal D}
  \bigl[\mathcal U(\hat y_S,y^\star)\bigr].
  \label{eq:task-quality}
\end{equation}
The selector uses edge-side information before upload.
Reference answers enter the evaluation criterion only.
We instantiate $A_e$ through greedy selection with a hierarchical attention-coverage proxy $F(S;r)$ (\Cref{sec:coverage}).

Our Qwen path shares the native 7B premerger encoder between the 3B edge and 7B cloud, with separate mergers~\citep{bai2025qwen25vl}.
InternVL2-1B/8B shares a 1B encoder with separate connectors~\citep{opengvlab2024internvl2}.

\subsection{Query Attention Extraction}
\label{sec:query-readouts}
The edge performs one prefill with the image features and the full question, without generating an answer.
Following LAST's last-query-token guidance~\citep{yang2026last}, we use the final question-content token as an anchor.
The preceding few content tokens can supply additional question context, which we retain through their attention responses.
Let $\mathbf a_{\ell,h}(t)\in\R_{\geq0}^{N}$ be native causal attention from text position $t$ to the image in edge layer $\ell$, head $h$.
We retain all layers and query heads.
Let $\mathcal T$ contain the final at most four question-content positions, with $t_{\mathrm{last}}=\max\mathcal T$.
Fixed answer-format suffixes are excluded only when identifying these positions. The full question remains in the model input.
From the same prefill, we obtain attention at the anchor ($b=1$) and its local tail context ($b=2$):
\begin{equation}
\begin{aligned}
  \mathbf q_{\ell,h}^{(1)}
    &=\mathbf a_{\ell,h}(t_{\mathrm{last}}),\\
  \mathbf q_{\ell,h}^{(2)}
    &=\frac{1}{|\mathcal T|}\sum_{t\in\mathcal T}\mathbf a_{\ell,h}(t).
\end{aligned}
  \label{eq:branches}
\end{equation}
The tail mean includes the endpoint and averages raw attention before normalization.
Each component separates visual attention mass from its distribution over visual tokens:
\begin{equation}
  \mu_{\ell,h}^{(b)}=\|\mathbf q_{\ell,h}^{(b)}\|_1,
  \qquad\mathbf p_{\ell,h}^{(b)}=\frac{\mathbf q_{\ell,h}^{(b)}}{\mu_{\ell,h}^{(b)}}.
\label{eq:maps}
\end{equation}
Normalization is over visual tokens, separately for each head.
A zero denominator yields a zero vector or scalar throughout.

\begin{table*}[t]
\centering
\fontsize{8}{8.8}\selectfont
\setlength{\tabcolsep}{1.7pt}
\setlength{\aboverulesep}{0.25ex}
\setlength{\belowrulesep}{0.4ex}
\caption{Qwen quality. Ours uses a 3B edge selector and 7B cloud decoder. All methods use a native 7B cloud decoder. $\dagger$: Qwen adaptations (IF-Prune uses a separate 2B selector); $\ddagger$: paper implementation. Panel, bold, Avg$_{15}$, and venue notation follow \Cref{tab:native_main}. Colors: \tablekey{imagefamily}{image-driven}, \tablekey{queryfamily}{question-conditioned}, \tablekey{setfamily}{set-aware}, and \tablekey{oursrow}{ours}.}
\label{tab:qwen_focus}
\resizebox{\textwidth}{!}{\begin{tabular}{@{}llrrrrrrrrrrrrrrrr@{}}
\toprule
\multicolumn{2}{l}{} & \multicolumn{4}{c}{Documents / OCR} & \multicolumn{3}{c}{General understanding} & \multicolumn{5}{c}{Reasoning / knowledge} & \multicolumn{3}{c}{Grounding} & \\
\cmidrule(lr){3-6}\cmidrule(lr){7-9}\cmidrule(lr){10-14}\cmidrule(lr){15-17}
Method & Venue & Doc & Chart & OCR & Info & GQA & POPE & MME & MMStar & AI2D & MMB-CN & SQA & SEED & RC & RC+ & RCg & Avg$_{15}$ \\
\midrule
\rowcolor{fullrow} Full (100\%) & -- & 90.73 & 81.74 & 67.50 & 75.75 & 62.50 & 84.85 & 83.93 & 49.33 & 80.38 & 78.91 & 87.50 & 71.52 & 85.26 & 84.06 & 80.87 & 77.66 \\
\midrule
\multicolumn{18}{@{}l}{\textit{12.5\% visual-token retention}} \\
\rowcolor{imagefamily} VisionZip & CVPR25 & 49.04 & 55.99 & 40.00 & 30.41 & 54.17 & 81.25 & 59.82 & 44.33 & 68.75 & 75.00 & 83.33 & 60.99 & 30.00 & 30.94 & 22.40 & 52.43 \\
\rowcolor{imagefamily} VisPruner & ICCV25 & 27.79 & 43.11 & 26.50 & 25.08 & 64.58 & 69.77 & 59.82 & 41.00 & 66.67 & 72.66 & \textbf{87.50} & 57.28 & 21.32 & 25.94 & 21.31 & 47.35 \\
\rowcolor{imagefamily} DivPrune & CVPR25 & 27.21 & 45.21 & 25.50 & 25.97 & \textbf{66.67} & 61.54 & 59.82 & 39.67 & 67.53 & 72.66 & 81.25 & 58.82 & 23.95 & 32.81 & 23.50 & 47.47 \\
\rowcolor{queryfamily} FastV & ECCV24 & 36.77 & 47.90 & 25.00 & 28.65 & 39.58 & 64.29 & 61.61 & 32.00 & 63.89 & 57.03 & 79.17 & 48.92 & 14.21 & 9.06 & 13.66 & 41.45 \\
\rowcolor{queryfamily} HAWK & CVPR26 & 47.44 & 59.28 & 36.50 & 38.17 & 43.75 & 68.97 & 64.29 & 39.33 & 70.31 & 66.41 & 81.25 & 51.39 & 15.53 & 13.44 & 10.93 & 47.13 \\
\rowcolor{queryfamily} IF-Prune$^\dagger$ & CVPR26 & 27.64 & 37.72 & 32.50 & 22.33 & 47.92 & 53.85 & 54.46 & 36.33 & 64.76 & 70.31 & 81.25 & 58.82 & 27.37 & 23.75 & 24.59 & 44.24 \\
\rowcolor{setfamily} DART & EMNLP25 & 29.65 & 42.81 & 36.00 & 23.79 & 45.83 & 68.97 & 63.39 & 38.00 & 65.45 & 75.00 & 81.25 & 53.25 & 9.21 & 4.38 & 3.83 & 42.72 \\
\rowcolor{setfamily} CDPruner$^\ddagger$ & NeurIPS25 & 28.41 & 32.04 & 22.00 & 23.65 & 56.25 & 64.29 & 54.46 & 38.67 & 71.70 & 73.44 & 85.42 & 63.16 & 25.53 & 30.31 & 22.95 & 46.15 \\
\rowcolor{setfamily} SCOPE$^\dagger$ & NeurIPS25 & 29.59 & 52.40 & 33.00 & 26.43 & 58.33 & 71.43 & 58.93 & 43.33 & 70.14 & 68.75 & 75.00 & 59.13 & 29.47 & 29.38 & 19.13 & 48.30 \\
\rowcolor{setfamily} ACPruner & 2026 & 43.50 & 50.90 & 41.00 & 31.64 & 58.33 & 79.59 & 66.96 & 42.67 & 71.35 & 74.22 & 81.25 & 62.85 & 23.68 & 26.25 & 17.49 & 51.45 \\
\rowcolor{oursrow} Ours & -- & \textbf{85.60} & \textbf{75.15} & \textbf{54.00} & \textbf{71.05} & 54.17 & \textbf{89.72} & \textbf{75.89} & \textbf{48.00} & \textbf{71.88} & \textbf{76.56} & 83.33 & \textbf{67.49} & \textbf{51.58} & \textbf{48.75} & \textbf{33.33} & \textbf{65.77} \\
\midrule
\multicolumn{18}{@{}l}{\textit{25\% visual-token retention}} \\
\rowcolor{imagefamily} VisionZip & CVPR25 & 64.54 & 67.37 & 49.50 & 45.51 & 62.50 & 79.59 & 73.21 & 47.00 & 76.22 & 78.12 & \textbf{87.50} & 65.02 & 56.32 & 63.75 & 54.10 & 64.68 \\
\rowcolor{imagefamily} VisPruner & ICCV25 & 41.65 & 54.19 & 41.50 & 35.45 & 60.42 & 65.06 & 66.96 & 42.33 & 70.83 & 76.56 & 85.42 & 65.33 & 51.84 & 64.06 & 43.17 & 57.65 \\
\rowcolor{imagefamily} DivPrune & CVPR25 & 42.66 & 56.29 & 39.50 & 31.36 & 60.42 & 67.42 & 70.54 & 41.67 & 69.79 & 75.00 & 83.33 & 63.47 & 59.21 & 65.94 & 56.28 & 58.86 \\
\rowcolor{queryfamily} FastV & ECCV24 & 61.28 & 67.37 & 48.00 & 45.50 & 56.25 & 77.42 & 69.64 & 42.33 & 72.05 & 76.56 & 83.33 & 59.44 & 38.42 & 40.00 & 38.80 & 58.43 \\
\rowcolor{queryfamily} HAWK & CVPR26 & 70.82 & 71.86 & 51.00 & 57.11 & 47.92 & 81.25 & \textbf{77.68} & 47.33 & 75.52 & 77.34 & 83.33 & 61.92 & 36.84 & 46.88 & 45.36 & 62.14 \\
\rowcolor{queryfamily} IF-Prune$^\dagger$ & CVPR26 & 45.46 & 52.99 & 40.00 & 31.65 & 54.17 & 68.97 & 73.21 & 42.33 & 72.05 & 75.78 & 81.25 & 65.33 & 56.32 & 56.25 & 50.27 & 57.74 \\
\rowcolor{setfamily} DART & EMNLP25 & 49.63 & 58.38 & 47.00 & 34.35 & 62.50 & 73.33 & 68.75 & 45.00 & 68.92 & 72.66 & \textbf{87.50} & 63.78 & 32.37 & 28.44 & 27.32 & 54.66 \\
\rowcolor{setfamily} CDPruner$^\ddagger$ & NeurIPS25 & 43.15 & 46.11 & 36.50 & 35.36 & 58.33 & 71.74 & 69.64 & 47.67 & 75.17 & 78.12 & \textbf{87.50} & 66.87 & 49.74 & 56.25 & 48.63 & 58.05 \\
\rowcolor{setfamily} SCOPE$^\dagger$ & NeurIPS25 & 48.54 & 69.46 & 49.00 & 42.19 & 58.33 & 68.97 & 69.64 & 47.00 & 75.00 & 77.34 & 85.42 & 64.09 & 60.00 & 70.31 & 56.28 & 62.77 \\
\rowcolor{setfamily} ACPruner & 2026 & 64.84 & 67.96 & 54.00 & 49.18 & \textbf{64.58} & 84.85 & \textbf{77.68} & \textbf{49.00} & 77.43 & 76.56 & 83.33 & 66.56 & 55.00 & 63.44 & 50.82 & 65.68 \\
\rowcolor{oursrow} Ours & -- & \textbf{90.96} & \textbf{78.14} & \textbf{57.00} & \textbf{77.12} & 60.42 & \textbf{91.43} & 73.21 & 47.67 & \textbf{78.82} & \textbf{78.91} & \textbf{87.50} & \textbf{70.28} & \textbf{77.63} & \textbf{76.88} & \textbf{73.22} & \textbf{74.61} \\
\bottomrule
\end{tabular}}
\end{table*}

\subsection{Meta Attention Extraction}
\label{sec:reference-readout}
The edge performs a meta prefill using the same visual features and the fixed prompt $q_0$, ``Describe the image.''
Once the visual features are available, the question and meta prefills are independent and can be scheduled concurrently when compute and memory resources permit.
Attention at the meta prompt's final content position gives $\mathbf u_{\ell,h}$, from which we obtain
\begin{equation}
  \nu_{\ell,h}=\|\mathbf u_{\ell,h}\|_1,
  \qquad\mathbf v_{\ell,h}=\frac{\mathbf u_{\ell,h}}{\nu_{\ell,h}}.
  \label{eq:reference-map}
\end{equation}
Both components share this meta-attention distribution. No answer is generated during the meta prefill.

\subsection{Meta-Guided Head and Layer Priors}
\label{sec:priors}
We combine query/meta-attention divergence, content-position consistency, and visual mass to weight the anchor and local-context responses.
\paragraph{Meta-attention contrast.}
For two probability vectors $\mathbf p$ and $\mathbf v$, their normalized Jensen--Shannon divergence~\citep{lin1991divergence} is
\begin{equation}
\begin{aligned}
  \JSD(\mathbf p,\mathbf v)
    &=\frac{\KL(\mathbf p\Vert\mathbf m)+\KL(\mathbf v\Vert\mathbf m)}{2\log 2},\\
  \mathbf m&=\tfrac12(\mathbf p+\mathbf v).
\end{aligned}
  \label{eq:js}
\end{equation}
Its value lies in $[0,1]$ and measures the change in spatial attention between the two prompts.

\paragraph{Content-position consistency.}
Tail consistency measures agreement across the question tail.
Normalize each position's vector as
$\mathbf w_{\ell,h}(t)=\mathbf a_{\ell,h}(t)/\|\mathbf a_{\ell,h}(t)\|_1$,
and let $\mathcal T^+_{\ell,h}$ contain the positions in $\mathcal T$ with positive visual mass.
For endpoint validity, set $s_{\ell,h}^{(1)}=1$ when $\mu_{\ell,h}^{(1)}>0$, and zero otherwise.
For tail context, consistency is the mean agreement with its positions:
\begin{equation}
  s_{\ell,h}^{(2)}=\frac{1}{|\mathcal T|}
    \sum_{t\in\mathcal T^+_{\ell,h}}
    \bigl[1-\JSD(\mathbf w_{\ell,h}(t),\mathbf p_{\ell,h}^{(2)})\bigr].
\label{eq:consistency}
\end{equation}
The denominator remains $|\mathcal T|$, so positions with zero mass contribute zero rather than being removed from the average.

\setcounter{dbltopnumber}{1}

\paragraph{Hierarchical priors.}
The anchor and local context retain their respective maps, priors, and coverage utilities. We omit $(b)$ below until combining utilities.
For each layer--head pair, define the meta-attention contrast
$R_{\ell,h}=s_{\ell,h}\JSD(\mathbf p_{\ell,h},\mathbf v_{\ell,h})$ when both visual masses are positive, and zero otherwise.
We use this consistency-weighted divergence together with the original visual mass to form head priors:
\begin{equation}
  \alpha_{\ell,h}=
  \frac{\mu_{\ell,h}(\epsilon+R_{\ell,h})}
       {\sum_g\mu_{\ell,g}(\epsilon+R_{\ell,g})},
  \qquad \epsilon=0.1.
  \label{eq:head-prior}
\end{equation}
Normalization is over heads within a layer, separately for each component.
Meta attention modulates these weights. Coverage uses the question distribution $\mathbf p_{\ell,h}$.
At the layer level, let $M_\ell=\sum_h\mu_{\ell,h}$ and define
\begin{equation}
\begin{aligned}
  \overline R_\ell
    &=\frac{\sum_h\sqrt{\mu_{\ell,h}\nu_{\ell,h}}\,R_{\ell,h}}
            {\sum_h\sqrt{\mu_{\ell,h}\nu_{\ell,h}}},\\
  \beta_\ell
    &=\frac{M_\ell(\epsilon+\overline R_\ell)}
            {\sum_j M_j(\epsilon+\overline R_j)}.
\end{aligned}
\label{eq:layer-prior}
\end{equation}
The geometric mean weights each response by attention mass under both prompts, and $\beta_\ell$ is normalized across layers.
The positive floor preserves a mass-based contribution when the meta-attention contrast is zero.
Maps and priors are computed once per image--question pair and reused across selections and budgets.
They are heuristic priorities for response coverage, not estimates of cloud-answer confidence.

\subsection{Budget-Conditioned Evidence Coverage}
\label{sec:coverage}
We score a subset by the attention mass it covers across heads and layers.
Concave rewards reduce the gain from repeatedly covering the same responses.
Within each component, let $p_{\ell,h}(i)$ denote the $i$th entry of $\mathbf p_{\ell,h}$.
For a selected set $S$, its covered mass in this head is
$c_{\ell,h}(S)=\sum_{i\in S}p_{\ell,h}(i)$.
\paragraph{Head and layer coverage.}
Within each component, we first apply a budget-scaled logarithm to each head's covered mass and aggregate with $\alpha$:
\begin{equation}
  G_\ell(S;r)
    =\sum_h\alpha_{\ell,h}\log\!\left(1+\frac{c_{\ell,h}(S)}r\right).
\label{eq:head-coverage}
\end{equation}
An outer logarithm then saturates layer coverage, followed by multiplication by the layer prior.
We sum the layer utilities and use endpoint coverage as the anchor of the selection score. Tail-context coverage supplies a fixed correction:
\begin{equation}
\begin{gathered}[b]
  F^{(b)}(S;r)
    =\sum_\ell\beta_\ell^{(b)}\log\!\left(1+G_\ell^{(b)}(S;r)\right),\\
  \medmuskip=2mu \thickmuskip=3mu
  F(S;r)=F^{(1)}(S;r)+\tfrac12\bigl[F^{(2)}(S;r)-F^{(1)}(S;r)\bigr].
\end{gathered}
\label{eq:objective}
\end{equation}
\setcounter{dbltopnumber}{1}
\setcounter{topnumber}{2}

Each component uses its own maps and priors for $S$. The context correction is applied after the head and layer coverage transformations, with a fixed coefficient of 0.5.
The budget sets both $K$ and saturation scale $r$, defining a separate objective before selection.
At smaller $r$, the same mass occupies a larger fraction of this scale.

\subsection{Token Selection and Cloud Inference}
\label{sec:execution}
\paragraph{Dynamic marginal gains.}
Starting from $S_0=\varnothing$, we repeatedly add the candidate with the largest exact marginal gain,
$\Delta(i\mid S;r)=F(S\cup\{i\};r)-F(S;r)$.
Each update adds $i^\star$ to $S$ and updates endpoint and tail covered masses, reducing later gains for already covered evidence while keeping priors fixed.
For each budget, we start from the empty set and make $K$ additions, breaking ties by the smallest source index.

For fixed nonnegative maps and priors, $F(\cdot;r)$ is normalized, monotone, and submodular.
Exact cardinality greedy inherits the standard $(1-1/e)$ approximation guarantee~\citep{nemhauser1978analysis} for this attention proxy.

Our implementation uses lazy gain updates that preserve the greedy rule over all heads, layers, and candidates.

The selected visual features are uploaded in source order to the cloud model for answer generation.

\section{Experiments}
\label{sec:experiments}
\subsection{Experimental Settings}
\label{sec:experiment_setup}
\noindent\textbf{Models.}
We use Qwen2.5-VL-3B for edge selection and Qwen2.5-VL-7B for cloud answering~\citep{bai2025qwen25vl}.
They share the native 7B visual encoder and retain separate mergers and decoders.
The InternVL quality comparison uses the native InternVL2-8B visual features and answering decoder across methods.

\noindent\textbf{Datasets.}
We evaluate our method on 15 fixed subsets comprising 4,056 questions across document and chart understanding~\citep{mathew2021docvqa,masry2022chartqa,liu2024ocrbench,mathew2022infographicvqa}, reasoning~\citep{hudson2019gqa,fu2025mme,chen2024mmstar,kembhavi2016ai2d,liu2024mmbench,lu2022scienceqa,li2023seedbench}, hallucination~\citep{li2023pope}, and grounding~\citep{yu2016referringcontext,mao2016refcocog}.
Additional component analyses are conducted on OCRVQA~\citep{mishra2019ocrvqa}, CCBench, MMBench-EN~\citep{liu2024mmbench}, and MMMU~\citep{yue2024mmmu}.
We preserve image groups, MME question pairs, and circular question groups when constructing the subsets.

\noindent\textbf{Baselines.}
We compare our method with HAWK~\citep{zhu2026hawk}, ACPruner~\citep{li2026acpruner}, DivPrune~\citep{alvar2025divprune}, VisPruner~\citep{zhang2025vispruner}, VisionZip~\citep{yang2025visionzip}, FastV~\citep{chen2024fastv}, DART~\citep{wen2025dart}, SCOPE~\citep{deng2025scope}, and CDPruner~\citep{zhang2025cdpruner}.
In particular, we additionally include IF-Prune~\citep{sun2026ifprune} as a baseline for both InternVL and Qwen.

\noindent\textbf{Evaluation Metrics.}
We retain each dataset's scoring rules, including ANLS, F1, and grounding accuracy at IoU$\geq0.5$.
Scores are reported on a percentage scale (MME divided by 28), and Avg$_{15}$ is the unweighted mean across 15 benchmark subsets.

\begin{figure}[t]
\centering
\includegraphics[width=\linewidth]{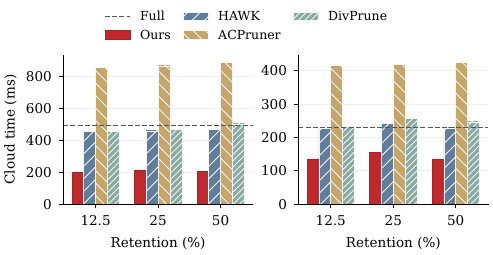}
\caption{Cloud latency on ChartQA (left) and MME (right), excluding edge/network costs. Native baselines include cloud-side encoding and selection. Ours receives selected features.}
\label{fig:cloud_cost}
\end{figure}

\subsection{Performance Evaluation Across Models and Retention Budgets}
\label{sec:native_quality}
\begin{table}[t]
\centering\fontsize{8.5}{10}\selectfont
\setlength{\tabcolsep}{2.5pt}
\caption{Quality comparison under similar edge--cloud architectures: edge selection, feature upload, and cloud answering. LAST is our Qwen adaptation. The encoder, cloud decoder, positions, and upload count are matched. Mean equally weights the eight datasets shown. Bold compares LAST and Ours.}
\label{tab:edgecloud_quality}
\begin{tabular*}{\linewidth}{@{\extracolsep{\fill}}lrrrrr@{}}
\toprule
 & & \multicolumn{2}{c}{12.5\%} & \multicolumn{2}{c}{25\%} \\
\cmidrule(lr){3-4}\cmidrule(l){5-6}
Dataset & Full & LAST & Ours & LAST & Ours \\
\midrule
DocVQA & 90.73 & 63.03 & \textbf{85.60} & 77.92 & \textbf{90.96} \\
ChartQA & 81.74 & 53.89 & \textbf{75.15} & 67.96 & \textbf{78.14} \\
InfoVQA & 75.75 & 41.86 & \textbf{71.05} & 52.29 & \textbf{77.12} \\
MME & 83.93 & 54.46 & \textbf{75.89} & 65.18 & \textbf{73.21} \\
RefCOCOg & 80.87 & 32.24 & \textbf{33.33} & 66.67 & \textbf{73.22} \\
GQA & 62.50 & 50.00 & \textbf{54.17} & 52.08 & \textbf{60.42} \\
ScienceQA & 87.50 & \textbf{85.42} & 83.33 & 79.17 & \textbf{87.50} \\
MMB-CN & 78.91 & 57.81 & \textbf{76.56} & \textbf{80.47} & 78.91 \\
\midrule
Mean & 80.24 & 54.84 & \textbf{69.39} & 67.72 & \textbf{77.44} \\
\bottomrule
\end{tabular*}
\end{table}

\noindent{\textbf{Performance across models.}} Table~\ref{tab:native_main} and Table~\ref{tab:qwen_focus} compare the visual token selection methods at 12.5\% and 25\% retention. On InternVL2-8B, our method achieves Avg$_{15}$ scores of 70.73 and 74.44, outperforming the strongest baseline, IF-Prune, by 2.38 and 2.57 points, respectively. With a Qwen2.5-VL-3B edge selector and a 7B cloud decoder, our method reaches 65.77 and 74.61, exceeding the best baselines by 13.34 and 8.93 points. The gains are particularly pronounced on document, chart, and infographic understanding tasks, demonstrating effective preservation of question-relevant visual evidence.

\noindent{\textbf{Performance across retention budgets.}} Figure~\ref{fig:dense_budget} further shows the advantage under tighter token budgets. On ChartQA, our method achieves 67.07 at 6.25\% retention, approaching ACPruner's 67.96 at 25\% retention while using only one-quarter as many tokens. On InternVL2-8B, reducing retention from 25\% to 12.5\% decreases Avg$_{15}$ by only 3.71 points, compared with 12.28 for ACPruner. These results suggest more effective evidence allocation under stringent upload constraints.

\begin{figure*}[!t]
\centering
\begin{minipage}[t]{0.48\textwidth}
\centering
\includegraphics[width=0.94\linewidth]{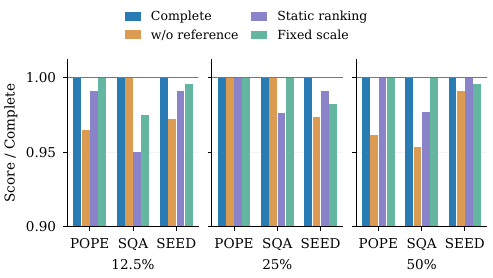}
\caption{Qwen component comparisons on selected POPE ($n=48$), ScienceQA (48), and SEED-IMG (323) cohorts, normalized by Complete. Each budget uses the same cohorts.}
\label{fig:qwen_ablation}
\end{minipage}\hfill
\begin{minipage}[t]{0.48\textwidth}
\centering
\includegraphics[width=0.94\linewidth]{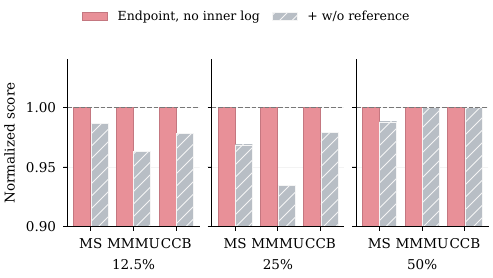}
\caption{Meta-guided prioritization with endpoint readout and linear head coverage on selected InternVL2-8B cohorts. MS: MMStar. CCB: CCBench. Scores are normalized by the endpoint baseline. The vertical axis starts at 0.90.}
\label{fig:endpoint_reference}
\end{minipage}
\end{figure*}

\subsection{Edge--Cloud Quality and Latency Analysis}
\label{sec:system_results}
\noindent\textbf{Quality under similar edge--cloud architectures.}
Both our method and the LAST adaptation select visual features at the edge, upload the selected features, and answer in the cloud. We match the encoder, cloud decoder, source positions, and upload count to compare selection quality within this common architecture. Across the eight datasets in \Cref{tab:edgecloud_quality}, our method exceeds LAST by 14.55 and 9.72 mean percentage points at 12.5\% and 25\% retention, respectively. Each dataset receives equal weight in this summary.

\begin{table}[htbp]
\centering\small
\setlength{\tabcolsep}{1pt}
\caption{End-to-end latency (s) with application-paced uploads at configured Mbps. LAST/Ours retain 12.5\%, Full uploads all features. Values average three-repeat medians over 16 fixed questions per dataset in one two-node session.}
\label{tab:edgecloud_network}
\begin{tabular*}{\linewidth}{@{\extracolsep{\fill}}lrrrrrrrrr@{}}
\toprule
Dataset & \multicolumn{3}{c}{DocVQA} & \multicolumn{3}{c}{ChartQA} & \multicolumn{3}{c}{InfoVQA} \\
\cmidrule(lr){2-4}\cmidrule(lr){5-7}\cmidrule(l){8-10}
Method & 10 & 100 & 1,000 & 10 & 100 & 1,000 & 10 & 100 & 1,000 \\
\midrule
Full & 11.43 & 2.69 & 1.99 & 5.55 & 1.10 & 0.69 & 10.28 & 2.08 & 1.32 \\
LAST & 3.01 & 2.02 & 1.90 & 1.19 & 0.63 & 0.55 & 2.32 & 1.28 & 1.19 \\
Ours & 4.20 & 3.06 & 2.63 & 1.37 & 0.82 & 0.74 & 2.52 & 1.49 & 1.38 \\
\bottomrule
\end{tabular*}
\end{table}

\noindent\textbf{Cloud-stage costs.}
Feature upload reduces cloud processing time on both ChartQA and MME (\Cref{fig:cloud_cost}).
On ChartQA at 12.5\%, latency drops from 493.25 to 198.08\,ms.
Smaller inputs and edge-side encoding free cloud resources for answering.
Cloud-stage latency averages each question's median over three synchronized repeats, with a dedicated GPU per worker.

\noindent\textbf{End-to-end latency and bandwidth.} 
Table~\ref{tab:edgecloud_network} shows that our method reduces end-to-end latency relative to Full across all three datasets, including ChartQA (5.55 to 1.37 s) and InfoVQA (10.28 to 2.52 s) at 10\ Mbps.
At 100\ Mbps, latency falls by 26.1\% on ChartQA and 28.5\% on InfoVQA, while DocVQA favors Full.
LAST is fastest throughout, but has lower answer quality at the same upload budget (\Cref{tab:edgecloud_quality}).

\subsection{Ablation Study}
\label{sec:component_analysis}
\begin{table}[t]
\centering
\caption{Qwen component scores on selected datasets at 12.5\% retention, except OCRVQA (25\%). Questions, model, and token count are fixed within each column. Bold marks the best score.}
\label{tab:ablation_main}
\fontsize{8}{9.5}\selectfont
\setlength{\tabcolsep}{2pt}
\begin{tabular*}{\linewidth}{@{\extracolsep{\fill}}lrrrr@{}}
\toprule
Variant & MMStar & ChartQA & OCRBench & OCRVQA \\
\midrule
Complete & \textbf{48.00} & \textbf{75.15} & \textbf{54.00} & \textbf{59.38} \\
w/o reference & 45.67 & 70.66 & 51.50 & 58.59 \\
Static ranking & 46.00 & 73.05 & 51.00 & 57.81 \\
Fixed scale & 46.00 & 74.55 & 52.50 & 57.81 \\
Pool heads & 47.33 & 74.25 & 53.50 & 58.59 \\
Pool heads/layers & 46.67 & 73.35 & 51.50 & 57.03 \\
\bottomrule
\end{tabular*}
\end{table}

\Cref{tab:ablation_main} isolates meta guidance, subset updates, budget scaling, and response structure at fixed token counts.

\noindent\textbf{Meta-guided prioritization.}
Meta-guided prioritization strengthens selection on MMStar, ChartQA, OCRBench, and OCRVQA, with a 4.49-point gain on ChartQA over visual-mass-only priors.
These tasks benefit from question-specific guidance, while DocVQA favors visual-mass-only priors.
Meta-guided prioritization also benefits all three plotted InternVL cohorts at 12.5\% and 25\% retention with an endpoint readout and linear head coverage (\Cref{fig:endpoint_reference}).

\noindent\textbf{Subset construction and budget scaling.}
Dynamic selection and budget scaling improve MMStar, ChartQA, OCRBench, and OCRVQA over their respective fixed alternatives.
Across budgets, meta-guided priors and budget scaling improve SEED-IMG, while dynamic updates improve ScienceQA (\Cref{fig:qwen_ablation}).

\noindent\textbf{Head and layer structure.}
Separate response states improve MMStar, ChartQA, OCRBench, and OCRVQA over both pooling variants (\Cref{tab:ablation_main}).
The larger OCRVQA gap after pooling both levels supports preserving response structure.
DocVQA benefits from head pooling, while retaining layer structure remains useful.

\section{Conclusion}
We presented a budget-conditioned visual evidence selection framework for edge--cloud question answering.
A compact edge VLM compares question and general-description attention to establish response priorities, tracks coverage separately across heads and layers, and selects original visual features for cloud inference.
The upload budget controls both the retained token count and the diminishing returns of additional coverage, allowing selection to adapt as evidence accumulates without training a pruning module.
Experiments with native InternVL2-8B and Qwen edge--cloud models show improved aggregate answer quality under constrained token budgets.
Comparisons with LAST under a similar feature-upload architecture further demonstrate higher mean quality at matched upload budgets, while latency measurements show benefits over full-feature upload when communication is costly.
These gains depend on balancing selection overhead against transmission savings.
Future work will evaluate parallel execution of the two independent prefills and scheduling under time-varying network conditions.

\clearpage
\RemoveFromHook{para/begin}[mainfit]
\pdfbookmark[1]{LLM Usage Statement}{llmusage}
\section*{LLM Usage Statement}
OpenAI ChatGPT and Codex were used to assist with research and experiment
planning, literature lookup, implementation and debugging of experimental
and analysis code, analysis of returned results, figure preparation, and
manuscript drafting and revision. This included multi-step agentic assistance
under author direction. The vision-language models evaluated as part of the
research and their inference protocols are described in the paper.
The authors take responsibility for the submitted content, including the
correctness of the claims, results, citations, and code.

{\small
  \pdfbookmark[1]{References}{references}
  \bibliographystyle{ieeenat_citation}
  \bibliography{references}
}
\clearpage
\setlength{\topmargin}{-0.25in}
\setlength{\textheight}{9.4in}
\onecolumn
\appendix
\raggedbottom
\linespread{1.035}\selectfont
\setlength{\parindent}{0pt}
\setlength{\parskip}{4pt plus 1pt}
\setlength{\intextsep}{9pt}
\setlength{\abovedisplayskip}{7pt}\setlength{\belowdisplayskip}{7pt}
\captionsetup{font=small,labelfont=bf,skip=4pt}
\setcounter{figure}{0}
\setcounter{table}{0}
\setcounter{equation}{0}
\setcounter{algorithm}{0}
\renewcommand{\thetable}{S\arabic{table}}
\renewcommand{\thefigure}{S\arabic{figure}}
\renewcommand{\thealgorithm}{S\arabic{algorithm}}
\renewcommand{\theequation}{S\arabic{equation}}
\renewcommand{\theHtable}{app.\arabic{table}}
\renewcommand{\theHfigure}{app.\arabic{figure}}
\renewcommand{\theHequation}{app.\arabic{equation}}
\providecommand{\theHalgorithm}{}
\renewcommand{\theHalgorithm}{app.\arabic{algorithm}}
\newcommand{\para}[1]{\par\textbf{#1.}\enspace}
\newcommand{\midtitle}[1]{\par\smallskip{\large\bfseries #1}\par}
\makeatletter
\renewcommand{\cvprsection}{\@startsection{section}{1}{\z@}{-9pt}{6pt}{\Large\bfseries}}
\makeatother
\begin{center}
{\LARGE\bfseries Supplementary Material\par}
\end{center}
\section{Selection algorithm and marginal gains}
The edge model computes its attention maps and priors once per image--question pair. It then selects a fresh set for each retention ratio \(r\). Algorithm~\ref{alg:selection} uses the notation of Sec.~\ref{sec:method}. The endpoint component reads the last question-content token. The tail component averages raw attention over the last four content tokens, or all content tokens for a shorter question.
\begin{algorithm}[H]
\caption{Select and transmit visual evidence at retention \(r\)}\label{alg:selection}
\begin{algorithmic}[1]
\setlength{\itemsep}{1.5pt}
\Require One or more images \(x\), question \(q\), retention \(0<r\leq1\)
\State Encode \(x\) to obtain \(N\) visual candidates \(Z\). Set \(K\gets\lceil rN\rceil\).
\State Run the question prefill on \((Z,q)\) and extract endpoint and tail attention.
\State Run a second prefill on the same features with \emph{Describe the image.} Read its final content token.
\State Form question maps \(p^{(b)}\), head priors \(\alpha^{(b)}\), and layer priors \(\beta^{(b)}\) (Eqs.~\ref{eq:branches}--\ref{eq:layer-prior}).
\State Initialize \(S\gets\varnothing\) and set all covered masses \(c^{(b)}_{\ell,h}\) to zero.
\If{both components have zero layer priors}
  \State \(S\gets\{\lfloor(j+\tfrac12)N/K\rfloor: j=0,\dots,K-1\}\)
\Else
  \For{\(k=1,\dots,K\)}
    \State Choose the unselected \(i\) with largest \(\Delta(i\mid S;r)\), breaking ties by smallest source index.
    \State Add \(i\) to \(S\). Update \(c^{(b)}_{\ell,h}\gets c^{(b)}_{\ell,h}+p^{(b)}_{\ell,h}(i)\) in both components.
  \EndFor
\EndIf
\State Send BF16 features \(Z_S\) in source order, indices, image-layout metadata, and \(q\).
\State Apply the cloud connector and generate the answer from the retained features.
\end{algorithmic}
\end{algorithm}
\para{Exact gain}Within one component \(b\), let \(c_{\ell,h}\) denote the covered question-attention mass and \(G_\ell\) the current layer utility (Eq.~\ref{eq:head-coverage}). Adding candidate \(i\) changes the inner layer sum by \(d_\ell\). Applying the outer logarithm gives the component gain,
\setlength{\jot}{5pt}
\begin{align}
d_\ell(i\mid S;r)&=\sum_h\alpha_{\ell,h}\log\!\left(1+\frac{p_{\ell,h}(i)}{r+c_{\ell,h}}\right),\\
\Delta^{(b)}(i\mid S;r)&=\sum_\ell\beta_\ell\log\!\left(1+\frac{d_\ell(i\mid S;r)}{1+G_\ell(S;r)}\right).
\end{align}
Each component uses its own maps, priors, and covered masses. Equation~\ref{eq:objective} gives \(\Delta=\tfrac12(\Delta^{(1)}+\Delta^{(2)})\). For fixed \(r\), all terms are nonnegative. As the selected set grows, each \(d_\ell\) decreases or stays constant and \(1+G_\ell\) increases or stays constant. The marginal gain thus decreases or stays constant. Greedy selection achieves the standard approximation guarantee for maximizing attention coverage at fixed \(K\).

\para{Implementation}Cached gains upper-bound current gains. We refresh candidates in blocks until the best refreshed gain exceeds the remaining bounds. Close comparisons trigger dense evaluation with the same tie rule. For \(B=2\) components, \(L\) layers, \(H\) heads, and \(N\) candidates, map storage is \(O(BLHN)\) and worst-case greedy work is \(O(KBLHN)\), in addition to the prefills.

\para{Replaying a selection}The accompanying code takes the two question readouts, meta attention, and consistency values from one Qwen validation example. Running \texttt{python replay.py} in the \texttt{anc/code} directory reproduces the archived greedy order for 33, 65, and 130 of the 260 candidates using either dense or cached updates.

\clearpage
\section{Evaluation sets and inference settings}
Table~\ref{tab:cohorts} lists the benchmarks, question counts, and scoring rules. From the evaluated subsets, we selected 15 for the main comparison (4,056 questions). Tables~\ref{tab:native_main} and~\ref{tab:qwen_focus} weight these 15 scores equally. We kept image groups, MME question pairs, and circular question groups together when forming each subset.
\begin{table}[H]\centering
\caption{Evaluation benchmarks.}\label{tab:cohorts}
\small\setlength{\tabcolsep}{3pt}\renewcommand{\arraystretch}{1.06}
\begin{tabularx}{\linewidth}{@{}l>{\raggedright\arraybackslash}Xrl@{}}
\toprule Benchmark & Description & Questions & Metric\\\midrule

AI2D~\citep{kembhavi2016ai2d} & Questions ask how labels, arrows, and spatial relationships convey meaning in school science diagrams. & 576 & Option acc. \\
\href{https://github.com/open-compass/MMBench}{CCBench} & Questions draw on knowledge of Chinese culture to identify and interpret what an image depicts. & 516 & Cyclic acc. \\
ChartQA~\citep{masry2022chartqa} & Questions require reading a chart and comparing values or performing arithmetic with them. & 334 & Relaxed acc. \\
DocVQA~\citep{mathew2021docvqa} & Questions ask for details on a document page, such as a name or date, using the text and its layout. & 48 & Local ANLS \\
GQA~\citep{hudson2019gqa} & Questions about natural scenes combine clues about objects, their attributes, and their relationships. & 48 & EM \\
InfoVQA~\citep{mathew2022infographicvqa} & Questions about infographics link text and numbers to visual cues such as icons, colors, and legends. & 720 & ANLS \\
MMBench-CN~\citep{liu2024mmbench} & Chinese multiple-choice questions probe visual perception and reasoning about the pictured scene. & 472 & Cyclic acc. \\
MMBench-EN~\citep{liu2024mmbench} & The English version of MMBench asks models to interpret image details and select the correct answer. & 492 & Cyclic acc. \\
MME~\citep{fu2025mme} & Pairs of yes/no questions about the same image test abilities such as recognition, counting, and reasoning. & 56 & Acc. + acc.$_+$ \\
MMMU~\citep{yue2024mmmu} & College-level questions pair subject knowledge with visual material such as charts, diagrams, or artworks. & 128 & MMMU acc. \\
MMStar~\citep{chen2024mmstar} & Multiple-choice questions are screened to require image evidence for perception and reasoning. & 300 & Option acc. \\
OCRBench~\citep{liu2024ocrbench} & Tasks include recognizing text in images, answering questions about that text, and extracting requested fields. & 200 & Substring acc. \\
OCRVQA~\citep{mishra2019ocrvqa} & Questions ask about a book's title, author, or other details visible on its cover. & 128 & EM \\
POPE~\citep{li2023pope} & Yes/no questions ask whether a named object appears in an image, testing whether the model reports objects that are absent. & 48 & F1 \\
RefCOCO~\citep{yu2016referringcontext} & A short expression identifies an object to locate, often through its appearance or position. & 380 & Acc.@IoU$\geq0.5$ \\
RefCOCO+~\citep{yu2016referringcontext} & The model locates an object from a description whose author could use appearance cues but could not use absolute location words. & 320 & Acc.@IoU$\geq0.5$ \\
RefCOCOg~\citep{mao2016refcocog} & Longer referring expressions describe the target object in context, often through its relationship to nearby objects. & 183 & Acc.@IoU$\geq0.5$ \\
ScienceQA~\citep{lu2022scienceqa} & School science questions ask models to use the supplied context and subject knowledge to choose an answer. & 48 & Strict option \\
SEED-IMG~\citep{li2023seedbench} & The image subset of SEED-Bench asks about scene content, object locations, and interactions in still images. & 323 & Generated option \\
\bottomrule\end{tabularx}
\end{table}

\para{Scoring}ANLS denotes average normalized Levenshtein similarity and EM denotes exact match. Cyclic accuracy requires correct answers for all supplied rotations of the options. MME combines accuracy with paired-question accuracy and is divided by 28 for display and averaging. For grounding, a predicted box is correct at intersection over union (IoU) of at least 0.5.
\para{Preprocessing}Qwen uses 256--1,280 candidate groups per image. For all methods, we use bicubic interpolation to resize the three OCRBench images smaller than the processor's 28-pixel minimum. For grounding, we convert Qwen's first parsed box from resized-image pixels to evaluation coordinates before IoU scoring.
\clearpage
\section{Quality at 50\% retention}
Tables~\ref{tab:native} and \ref{tab:qwen} extend Tables~\ref{tab:native_main} and~\ref{tab:qwen_focus} to a larger retention budget on the same questions. The native InternVL selector reaches 76.26 on Avg\(_{15}\), versus 76.93 with all features. Qwen with the 3B edge selector reaches 77.88, versus 77.66 for Full. On Qwen, OCRBench favors ACPruner and ChartQA favors HAWK, while Ours reaches 94.44 on DocVQA.
\para{Baselines}Qwen HAWK uses its 28-head calibration. ACPruner uses spaCy noun extraction. FastV and DART retain full early-layer context before pruning, and DART uses its original floor quota. IF-Prune uses a trained InternVL2.5-1B or Qwen2-VL-2B selector with the corresponding larger answering model. SCOPE is adapted to each backbone. CDPruner follows the published conditional-diversity procedure. In the matched Qwen comparison, LAST uses pooled question-endpoint attention and weighted cosine \(k\)-center selection on four-patch groups. LAST and Ours share the encoder, cloud decoder, positional policy, and upload count.
\begin{table}[H]\centering
\caption{Native InternVL2-8B at 50\% retention. Full retains all features. Bold marks the highest score among compressed methods in each row, including ties. Table~\ref{tab:native_main} reports IF-Prune, SCOPE, and CDPruner at 12.5\% and 25\% retention.}\label{tab:native}
\fontsize{8.7}{10.1}\selectfont\setlength{\tabcolsep}{1.3pt}\renewcommand{\arraystretch}{1.1}
\begin{tabular*}{\linewidth}{@{\extracolsep{\fill}}l*{9}{r}@{}}
\toprule
Dataset & Full & VisionZip & VisPruner & DivPrune & FastV & HAWK & DART & ACPruner & Ours \\
\midrule
DocVQA & 73.78 & 66.05 & 67.12 & 62.52 & 60.58 & 68.40 & 66.36 & 72.09 & \textbf{73.78} \\
ChartQA & 82.63 & 76.05 & 76.35 & 76.65 & 76.95 & 76.05 & 75.75 & 80.84 & \textbf{82.63} \\
OCRBench & 79.00 & 64.00 & 52.50 & 62.50 & 68.00 & 69.00 & 70.50 & 70.00 & \textbf{73.00} \\
InfoVQA & 61.38 & 51.39 & 49.75 & 46.83 & 47.27 & 47.72 & 49.79 & 53.68 & \textbf{60.58} \\
GQA & 64.58 & 62.50 & 62.50 & 56.25 & 58.33 & \textbf{64.58} & 58.33 & \textbf{64.58} & \textbf{64.58} \\
POPE & 71.74 & 67.42 & 69.77 & 67.42 & 74.16 & 71.74 & \textbf{75.79} & \textbf{75.79} & \textbf{75.79} \\
MME & 81.25 & \textbf{81.25} & 78.57 & 75.89 & 78.57 & 77.68 & \textbf{81.25} & 77.68 & 78.57 \\
MMStar & 56.67 & 53.67 & 54.00 & 54.33 & 54.33 & 53.00 & 51.00 & 54.00 & \textbf{55.00} \\
AI2D & 85.94 & 85.42 & 82.99 & 85.07 & 83.68 & 83.33 & 81.60 & 85.42 & \textbf{85.59} \\
MMBench-CN & 82.81 & 76.56 & 77.34 & \textbf{82.81} & 78.12 & 80.47 & 76.56 & \textbf{82.81} & 80.47 \\
ScienceQA & 93.75 & \textbf{93.75} & \textbf{93.75} & \textbf{93.75} & \textbf{93.75} & 91.67 & \textbf{93.75} & \textbf{93.75} & \textbf{93.75} \\
SEED-IMG & 76.47 & 71.83 & 75.23 & 74.30 & 73.07 & 72.76 & 73.37 & 75.85 & \textbf{76.16} \\
RefCOCO & 86.32 & 77.89 & 77.11 & 74.47 & 76.58 & 75.79 & 74.21 & 81.32 & \textbf{85.26} \\
RefCOCO+ & 80.00 & 75.00 & 75.00 & 73.75 & 70.00 & 72.50 & 75.31 & 78.44 & \textbf{80.62} \\
RefCOCOg & 77.60 & 67.21 & 70.49 & 69.95 & 63.93 & 59.56 & 68.85 & 71.04 & \textbf{78.14} \\
\midrule
Avg$_{15}$ & 76.93 & 71.33 & 70.83 & 70.43 & 70.49 & 70.95 & 71.50 & 74.49 & \textbf{76.26} \\
\bottomrule\end{tabular*}

\end{table}

\begin{table}[H]\centering
\caption{Qwen at 50\% retention. Ours uses the 3B edge selector and 7B cloud decoder. IF-Prune selects features with a trained 2B model. All methods use the native 7B answering decoder. Bold marks the highest compressed score in each row, including ties.}\label{tab:qwen}
\fontsize{8.7}{10.1}\selectfont\setlength{\tabcolsep}{1.3pt}\renewcommand{\arraystretch}{1.1}
\begin{tabular*}{\linewidth}{@{\extracolsep{\fill}}l*{12}{r}@{}}
\toprule
Dataset & Full & VisionZip & VisPruner & DivPrune & FastV & HAWK & IF-Prune & DART & CDPruner & SCOPE & ACPruner & Ours \\
\midrule
DocVQA & 90.73 & 82.80 & 83.54 & 70.31 & 86.20 & 88.20 & 66.81 & 69.09 & 70.10 & 83.20 & 83.19 & \textbf{94.44} \\
ChartQA & 81.74 & 79.94 & 76.05 & 69.16 & 76.35 & \textbf{80.54} & 73.05 & 73.05 & 64.07 & 79.34 & 80.24 & 79.94 \\
OCRBench & 67.50 & 65.00 & 59.50 & 54.00 & 62.50 & 65.50 & 57.50 & 58.50 & 49.50 & 63.50 & \textbf{67.00} & 63.00 \\
InfoVQA & 75.75 & 66.87 & 60.42 & 49.11 & 66.99 & 70.96 & 53.69 & 51.72 & 54.43 & 60.42 & 67.83 & \textbf{75.86} \\
GQA & 62.50 & 62.50 & 64.58 & \textbf{66.67} & 56.25 & 60.42 & 64.58 & 64.58 & 56.25 & 62.50 & \textbf{66.67} & 64.58 \\
POPE & 84.85 & 84.85 & 77.42 & 71.74 & 84.85 & 84.85 & 77.42 & 81.25 & 81.25 & 77.42 & 84.85 & \textbf{88.24} \\
MME & 83.93 & 80.36 & 80.36 & 75.00 & 80.36 & 83.04 & 81.25 & 75.89 & 78.57 & \textbf{83.93} & 78.57 & 80.36 \\
MMStar & 49.33 & \textbf{51.33} & 51.00 & 47.00 & 46.67 & 48.67 & 50.33 & 49.33 & 50.00 & \textbf{51.33} & 48.00 & 50.33 \\
AI2D & 80.38 & 77.78 & 77.43 & 75.52 & 77.60 & 78.47 & 76.04 & 74.48 & 78.99 & 78.65 & 78.82 & \textbf{79.17} \\
MMBench-CN & 78.91 & 75.78 & 76.56 & 74.22 & 77.34 & 77.34 & 78.12 & 76.56 & 76.56 & 78.12 & 78.12 & \textbf{79.69} \\
ScienceQA & 87.50 & 87.50 & 87.50 & 83.33 & 85.42 & 87.50 & 85.42 & 87.50 & 87.50 & 85.42 & 87.50 & \textbf{89.58} \\
SEED-IMG & 71.52 & 67.80 & 66.56 & 65.94 & 65.33 & 66.56 & 69.04 & 67.18 & \textbf{71.21} & 69.04 & 69.66 & 69.97 \\
RefCOCO & 85.26 & 78.42 & 76.84 & 72.11 & 71.05 & 73.16 & 75.53 & 77.63 & 73.68 & 78.68 & 79.74 & \textbf{85.53} \\
RefCOCO+ & 84.06 & 80.62 & 80.00 & 72.50 & 73.12 & 75.94 & 78.12 & 76.88 & 74.69 & 82.81 & 78.12 & \textbf{85.00} \\
RefCOCOg & 80.87 & 77.05 & 75.41 & 66.12 & 67.76 & 72.68 & 77.60 & 66.12 & 72.13 & 77.05 & 76.50 & \textbf{82.51} \\
\midrule
Avg$_{15}$ & 77.66 & 74.57 & 72.88 & 67.52 & 71.85 & 74.25 & 70.97 & 69.99 & 69.26 & 74.09 & 74.99 & \textbf{77.88} \\
\bottomrule\end{tabular*}

\end{table}

\clearpage
\section{Retention sweeps and component analyses}
The full Qwen sweep covers six subsets (1,613 questions). Additional budget and component runs on these subsets produced 33,873 predictions. Table~\ref{tab:dense} reports four of the six subsets. At 6.25\% retention, Ours scores 66.50 on InfoVQA compared with 25.09 for ACPruner and 23.94 for VisionZip. At 75\%, the three InfoVQA scores are within two points. On MMMU, ACPruner has the highest score at every measured budget.
\begin{table}[H]\centering
\caption{Qwen scores on four subsets across seven retention ratios. Within each dataset and budget, bold marks the best of the three methods. Ours uses the 3B/7B edge--cloud path. ACPruner and VisionZip use native 7B selection.}\label{tab:dense}
\small\renewcommand{\arraystretch}{1.18}
\begin{tabular*}{.97\linewidth}{@{\extracolsep{\fill}}llrrrrrrr@{}}
\toprule Dataset & Method & 6.25\% & 12.5\% & 18.75\% & 25\% & 37.5\% & 50\% & 75\%\\\midrule

ChartQA & Ours & \textbf{67.07} & \textbf{75.15} & \textbf{77.25} & \textbf{78.14} & 77.84 & 79.94 & 80.24 \\
 & ACPruner & 35.63 & 50.90 & 58.08 & 67.96 & 74.85 & \textbf{80.24} & \textbf{80.84} \\
 & VisionZip & 35.03 & 55.99 & 64.67 & 67.37 & \textbf{78.14} & 79.94 & 79.04 \\
\midrule
InfoVQA & Ours & \textbf{66.50} & \textbf{71.05} & \textbf{74.88} & \textbf{77.12} & \textbf{76.19} & \textbf{75.86} & \textbf{76.30} \\
 & ACPruner & 25.09 & 31.64 & 41.38 & 49.18 & 58.72 & 67.83 & 74.54 \\
 & VisionZip & 23.94 & 30.41 & 39.07 & 45.51 & 56.97 & 66.87 & 74.47 \\
\midrule
OCRBench & Ours & \textbf{44.50} & \textbf{54.00} & \textbf{55.00} & \textbf{57.00} & 61.50 & 63.00 & 66.00 \\
 & ACPruner & 28.00 & 41.00 & 47.50 & 54.00 & \textbf{63.50} & \textbf{67.00} & \textbf{67.00} \\
 & VisionZip & 24.50 & 40.00 & 48.00 & 49.50 & 60.00 & 65.00 & 66.50 \\
\midrule
RefCOCOg & Ours & \textbf{16.39} & \textbf{33.33} & \textbf{59.56} & \textbf{73.22} & \textbf{76.50} & \textbf{82.51} & 80.33 \\
 & ACPruner & 6.01 & 17.49 & 36.61 & 50.82 & 69.95 & 76.50 & \textbf{80.87} \\
 & VisionZip & 14.21 & 22.40 & 39.34 & 54.10 & 71.04 & 77.05 & 80.33 \\
\bottomrule\end{tabular*}
\end{table}

\midtitle{Component effects in native InternVL2-8B}
\begin{minipage}[c]{.55\linewidth}\captionsetup{type=figure}\centering
\includegraphics[width=\linewidth]{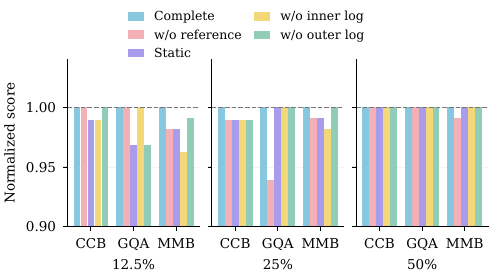}
\caption{Native InternVL2-8B component scores normalized to Complete within each dataset and budget. CCB is CCBench and MMB is MMBench-EN.}\label{fig:components}
\end{minipage}\hfill
\begin{minipage}[c]{.41\linewidth}
After evaluation, we chose CCBench, GQA, and MMBench-EN for the component comparison across three budgets (Fig.~\ref{fig:components}). Figure~\ref{fig:endpoint_reference} varies meta guidance on MMStar, MMMU, and CCBench with a fixed endpoint readout and linear head coverage.
\end{minipage}

\para{Qwen controls}At each budget, the variants share the questions, input features, two prefills, and number of uploaded features. \emph{Mass only} uses visual-mass priors. \emph{Static} ranks candidates by their gains at the empty set. \emph{Fixed scale} sets the saturation scale to one. One pooling variant combines heads within each layer. The other pools across both heads and layers. At 12.5\%, meta guidance raises the ChartQA score from 70.66 to 75.15, while DocVQA favors mass-only priors (90.09 versus 85.60). We chose POPE, ScienceQA, and SEED-IMG after evaluation for the comparison in Fig.~\ref{fig:qwen_ablation}.

\clearpage
\section{Cloud computation and feature transfer}
Table~\ref{tab:cloud} reports cloud inference time and memory use. We time three synchronized cloud calls per question and average the per-question medians. Workers use dedicated GPUs and share CPU and storage. Native baselines encode images and select features on the cloud. Our edge model performs both steps and sends the selected features to the cloud decoder.
\begin{table}[H]\centering
\caption{Cloud-stage scores and resource use. Latency is in milliseconds, the prefill KV cache is in MiB, and peak allocated memory including resident weights is in GiB. \(r\) is the percentage of visual tokens retained.}\label{tab:cloud}
\small\renewcommand{\arraystretch}{1.20}
\begin{tabular*}{.97\linewidth}{@{\extracolsep{\fill}}lr*{8}{r}@{}}
\toprule & & \multicolumn{4}{c}{ChartQA} & \multicolumn{4}{c}{MME}\\
\cmidrule(lr){3-6}\cmidrule(l){7-10}
Method & \(r\) & Score & Latency & KV & Memory & Score & Latency & KV & Memory\\\midrule

ACPruner & 12.5 & 50.90 & 854.80 & 6.66 & 19.53 & 66.96 & 415.26 & 4.09 & 15.73 \\
ACPruner & 25 & 67.96 & 866.60 & 10.75 & 19.53 & 77.68 & 418.64 & 5.95 & 15.73 \\
ACPruner & 50 & 80.24 & 889.51 & 18.95 & 19.53 & 78.57 & 425.48 & 9.68 & 15.73 \\
DivPrune & 12.5 & 45.21 & 456.05 & 6.66 & 19.53 & 59.82 & 232.24 & 4.09 & 15.73 \\
DivPrune & 25 & 56.29 & 469.10 & 10.75 & 19.53 & 70.54 & 256.25 & 5.95 & 15.73 \\
DivPrune & 50 & 69.16 & 503.01 & 18.95 & 19.53 & 75.00 & 246.21 & 9.68 & 15.73 \\
Full & 100 & 81.74 & 493.25 & 35.36 & 19.53 & 83.93 & 228.76 & 17.17 & 15.73 \\
HAWK & 12.5 & 59.28 & 454.20 & 6.66 & 19.53 & 64.29 & 227.54 & 4.09 & 15.73 \\
HAWK & 25 & 71.86 & 458.66 & 10.75 & 19.53 & 77.68 & 242.81 & 5.95 & 15.73 \\
HAWK & 50 & 80.54 & 469.05 & 18.95 & 19.53 & 83.04 & 228.28 & 9.68 & 15.73 \\
Ours & 12.5 & 75.15 & 198.08 & 6.66 & 15.52 & 75.89 & 133.51 & 4.09 & 15.49 \\
Ours & 25 & 78.14 & 211.16 & 10.75 & 15.55 & 73.21 & 153.90 & 5.95 & 15.50 \\
Ours & 50 & 79.94 & 206.21 & 18.95 & 15.68 & 80.36 & 135.43 & 9.68 & 15.52 \\
\bottomrule\end{tabular*}
\end{table}

\para{Cloud latency and memory}On ChartQA, retaining 12.5\% of the features reduces cloud time from 493.25 to 198.08\,ms and the prefill cache from 35.36 to 6.66\,MiB. On MME, the corresponding times are 228.76 and 133.51\,ms. The cloud retains its decoder weights across budgets, so peak memory changes much less than the cache size.
\midtitle{Model and upload boundaries}
\para{Qwen}The 3B edge selector and 7B cloud model share the native 7B premerger visual encoder. Each keeps its own merger and language model. Each candidate contains four 1,280-dimensional patch features. All candidates across the input images compete for \(K\) slots. The cloud uses original three-axis positions with compact cache indices. Evaluation uses BF16 and cached greedy decoding capped at 32 new tokens.
\para{InternVL}The native quality comparison fixes InternVL2-8B visual features and the answering decoder across methods. Grounding uses uncached generation. The separate 1B/8B feature-upload implementation shares the 1B visual encoder and retains model-specific connectors. It uses 4,096-dimensional candidates and compact prompt positions.
\midtitle{Communication cost}
Each retained Qwen candidate contributes \(4\times1{,}280\) BF16 values, or 10,240 bytes. The 1B/8B InternVL upload uses 8,192 bytes per candidate. With candidate width \(d\), the application sends \(2dK\) feature bytes plus the serialized question, indices, and layout metadata. Transport headers add overhead on the link.

For a serialized request and response, let \(W_\uparrow,W_\downarrow\) be the bit rates, \(L_\uparrow,L_\downarrow\) the one-way propagation times, and \(\mathcal B_\uparrow,\mathcal B_\downarrow\) the transmitted byte counts. The cost model is
\begin{equation}
T_{\rm total}=T_{\rm edge}+T_{\rm codec}+T_{\rm cloud}
 + L_\uparrow + 8\mathcal B_\uparrow/W_\uparrow
 + L_\downarrow + 8\mathcal B_\downarrow/W_\downarrow .
\end{equation}
\(T_{\rm edge}\) covers image encoding, both prefills, prior construction, and selection. \(T_{\rm codec}\) covers feature export, serialization, and deserialization. The two prefills read the same encoded image features and run sequentially in the latency experiments.
\clearpage
\section{End-to-end latency under paced uploads}
We timed 5,040 requests in the repeat session on two nodes. Each of three datasets contributed 16 fixed questions. We evaluated seven configurations (Full and three budgets each for LAST and Ours) at five upload rates with three repetitions. After warmup, timing started with decoded RGB images in edge memory and ended when the complete answer arrived. The timed path included packet validation and receiver instrumentation.
\begin{table}[H]\centering
\caption{End-to-end latency in seconds at each configured rate. Each cell averages the 16 per-question medians over three repeats. Full provides the common 100\% reference. Table~\ref{tab:edgecloud_network} shows the 12.5\% comparison at 10, 100, and 1,000\,Mbps.}\label{tab:network}
\small\renewcommand{\arraystretch}{1.27}
\begin{tabular*}{.98\linewidth}{@{\extracolsep{\fill}}llrrrrr@{}}
\toprule & & \multicolumn{5}{c}{Configured TCP upload rate (Mbps)}\\\cmidrule(l){3-7}
Dataset & Method / retention & 10 & 50 & 100 & 316.228 & 1,000\\\midrule

DocVQA & Full (100\%) & 11.430 & 3.708 & 2.686 & 1.997 & 1.987 \\
 & LAST / 12.5\% & 3.012 & 2.183 & 2.023 & 1.989 & 1.898 \\
 & Ours / 12.5\% & 4.196 & 3.110 & 3.063 & 3.026 & 2.627 \\
 & LAST / 25\% & 4.338 & 2.478 & 2.270 & 2.160 & 2.106 \\
 & Ours / 25\% & 5.419 & 3.449 & 3.151 & 3.137 & 3.036 \\
 & LAST / 50\% & 6.984 & 2.954 & 2.619 & 2.364 & 2.077 \\
 & Ours / 50\% & 7.500 & 3.857 & 3.372 & 3.026 & 3.081 \\
\midrule
ChartQA & Full (100\%) & 5.546 & 1.598 & 1.103 & 0.761 & 0.686 \\
 & LAST / 12.5\% & 1.185 & 0.681 & 0.627 & 0.570 & 0.553 \\
 & Ours / 12.5\% & 1.370 & 0.871 & 0.816 & 0.759 & 0.744 \\
 & LAST / 25\% & 1.892 & 0.903 & 0.784 & 0.688 & 0.655 \\
 & Ours / 25\% & 2.020 & 1.033 & 0.905 & 0.812 & 0.786 \\
 & LAST / 50\% & 3.102 & 1.121 & 0.873 & 0.707 & 0.658 \\
 & Ours / 50\% & 3.255 & 1.278 & 1.033 & 0.862 & 0.809 \\
\midrule
InfoVQA & Full (100\%) & 10.281 & 2.991 & 2.079 & 1.449 & 1.320 \\
 & LAST / 12.5\% & 2.316 & 1.402 & 1.284 & 1.204 & 1.187 \\
 & Ours / 12.5\% & 2.519 & 1.608 & 1.487 & 1.410 & 1.378 \\
 & LAST / 25\% & 3.613 & 1.770 & 1.542 & 1.385 & 1.355 \\
 & Ours / 25\% & 3.694 & 1.870 & 1.642 & 1.492 & 1.440 \\
 & LAST / 50\% & 6.018 & 2.338 & 1.884 & 1.572 & 1.509 \\
 & Ours / 50\% & 6.090 & 2.446 & 1.987 & 1.683 & 1.619 \\
\bottomrule\end{tabular*}
\end{table}

\para{Effect of bandwidth}At 10\,Mbps and 12.5\% retention, Ours reduces latency relative to Full on all three datasets. At 100\,Mbps, the same configuration saves time on ChartQA and InfoVQA, while DocVQA favors Full. At 1,000\,Mbps Full is faster than Ours on all three. LAST has lower latency than Ours in all 45 comparisons. Table~\ref{tab:edgecloud_quality} compares answer quality at matched upload counts.
\para{Measurement variability}The application paced uploads over the server link using its native propagation delay. Across the two sessions, the selected feature counts, packet hashes, and predictions matched. At 100\,Mbps and 12.5\% retention on DocVQA, edge time for Ours rose from 1,227.9 to 2,696.4\,ms. Cloud time changed from 248.1 to 242.0\,ms and upload acknowledgment time from 121.7 to 122.2\,ms.
\clearpage
\section{Two InfoVQA cases at a fixed upload budget}
After evaluating native InternVL2-8B on the 720 InfoVQA questions, we chose two examples from the cohort used in Fig.~\ref{fig:prestudy_observations}(a). The masks show the local tiles. The model also receives the selected thumbnail features.
\begin{figure}[H]\centering
\includegraphics[width=.68\linewidth]{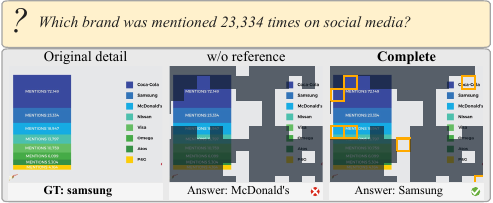}
\caption{Brand identification (InfoVQA 97361). From left to right, source detail, visual-mass-only priors, and Complete. Dark cells indicate omitted tokens. Amber outlines mark cells added by Complete. Both methods retain 160 of 1,280 tokens.}\label{fig:brand}
\end{figure}
\para{Reading a chart legend}The question asks which brand was mentioned 23,334 times on social media. Answering requires matching that value to its legend entry. Both selections retain parts of the value and legend. With mass-only priors the model answers McDonald's. With meta-guided priors it answers Samsung, the correct brand. Across all 720 questions at 12.5\% retention, Complete scores higher than the mass-only control on 38 questions, ties on 654, and scores lower on 28.
\begin{figure}[H]\centering
\includegraphics[width=.68\linewidth]{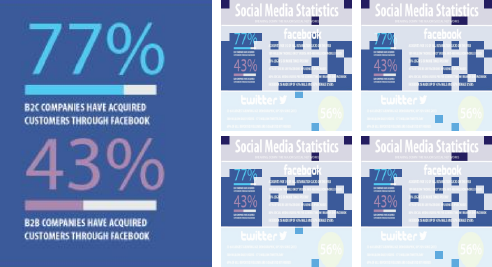}
\caption{Category--value association (InfoVQA 98251 and 98254). The source detail is at left. The two rows at right correspond to B2B and B2C, and the columns to static ranking and Complete. Faded cells are omitted tokens. Both methods retain 96 of 768 tokens.}\label{fig:pair}
\end{figure}
\para{Reversing two values}Static ranking answers 77\% for B2B and 43\% for B2C. Complete answers 43\% and 77\%, both correct. The mass-only control gives the same two correct answers. Static ranking and Complete each retain parts of both numeric regions. Across the 720 questions, Complete outscored static ranking on 41, tied on 635, and scored lower on 44.

\end{document}